\documentclass[10pt,twocolumn,letterpaper]{article}

\usepackage[pagenumbers]{cvpr} 

\usepackage{lipsum} 

\renewcommand{\paragraph}[1]{\vspace{.5em}\noindent\textbf{#1.}}

\usepackage{amsmath,amssymb,amsthm}
\usepackage[most]{tcolorbox}
\usepackage{xcolor}
\usepackage{multirow,multicol,booktabs}
\usepackage[table]{xcolor} 
\usepackage{mathrsfs}
\usepackage{verbatim}
\usepackage{xcolor}
\usepackage{soul}

\newcommand{\hlcell}{\cellcolor{blue!10}}

\definecolor{pumpkinorange}{HTML}{E87500}
\DeclareRobustCommand{\Pump}{%
  \textbf{\textsc{%
    \textcolor{black}{P}%
    \textcolor{pumpkinorange!17!black}{u}%
    \textcolor{pumpkinorange!33!black}{m}%
    \textcolor{pumpkinorange!50!black}{p}}}}

\DeclareRobustCommand{\Kin}{%
  \textbf{\textsc{%
    \textcolor{pumpkinorange!67!black}{K}%
    \textcolor{pumpkinorange!83!black}{i}%
    \textcolor{pumpkinorange}{n}}}}

\DeclareRobustCommand{\PumpKin}{\Pump{}\Kin{}}
    
\DeclareRobustCommand{\GreenTriangle}{\begin{tikzpicture}[baseline={(0,0)}]
    \filldraw[fill=green!70!black, draw=green!40!black] (0,0) -- (0.6ex,1.2ex) -- (1.2ex,0) -- cycle;
\end{tikzpicture}}
\DeclareRobustCommand{\BlueCircle}{\begin{tikzpicture}[baseline={(0,0)}, x=1ex, y=1ex], y=0.6 to match the alignment center of the triangle
        \filldraw[fill=blue!70!black, draw=blue!40!black] (0.6,0.6) circle (0.6);
    \end{tikzpicture}}

\definecolor{mathblue}{RGB}{45,85,130}

\newtheorem{innerdefinition}{Definition}[section]
\newtheorem{innerobservation}[innerdefinition]{Observation}
\newtheorem{innerproposition}{Proposition}[section]
\newtheorem{innertheorem}{Theorem}[section]
\newtheorem{innerlemma}{Lemma}[section]
\newtheorem{innercorollary}{Corollary}[section]

\newenvironment{observation}[2]{%
  \begin{innerobservation}[#1]\label{obs:#2}%
}{%
  \end{innerobservation}%
}

\newenvironment{proposition}[2]{%
  \begin{innerproposition}[#1]\label{prop:#2}%
}{%
  \end{innerproposition}%
}

\definecolor{cvprblue}{rgb}{0.21,0.49,0.74}
\usepackage[pagebackref,breaklinks,colorlinks,allcolors=cvprblue]{hyperref}

\def\confName{CVPR}
\def\confYear{2027}

\title{PumpKin: Shared-Dynamics Imagination Approach to \\ Long-tailed Video Scene Graph Generation}

\author{Huu-Thien Tran${}^1$, Thanh-Dat Truong${}^1$, Nemanja Djuric${}^2$, Khoa Luu${}^1$\\
{\normalsize ${}^1$CVIU Lab, University of Arkansas, AR, USA \;\;\; ${}^2$Aurora Innovation}\\
{\tt\small \{ht035,tt032,khoaluu\}@uark.edu, djurikom@gmail.com}\\
\small{\url{http://uark-cviu.github.io/projects/PumpKin}}
}

\begin{document}
\maketitle
\begin{abstract}
Video scene graph generation learns evolving relationships from annotations with highly unequal predicate frequencies.
Class balancing adjusts the influence of tail relations, but their few observations may still cover only a narrow range of interaction states.
We investigate whether dynamical kinship, shared patterns of interaction-state evolution across predicates, can help supply some of this missing variation.
A balanced-risk analysis separates class-prior correction from the estimation of within-relation losses. 
It also characterizes the mismatch introduced by imagined states and identifies when screening reduces contamination without excessively suppressing valid variation.
This perspective motivates \PumpKin{}, which uses dynamical kinship across predicates to supplement the few observed examples of a tail relation with plausible variations in how that relation unfolds.
\underline{P}redictive s\underline{u}pplementation via i\underline{m}agined \underline{p}roposals (\Pump{}) generates additional interaction states and screens them for compatibility before training.
\underline{K}inship-guided \underline{i}nference \underline{n}udging (\Kin{}) draws on predictive kinship to refine relation predictions through bounded score corrections.
Experiments on PVSG and SVG2-V under a supplied-track protocol show significantly improved temporal relation localization and frame-level prediction, with larger gains for tail relations.\footnote{Code and models will be published to the research community.}
\end{abstract}    
\section{Introduction}
\label{sec:introduction}

\begin{figure}
\centering
\includegraphics[width=\linewidth]{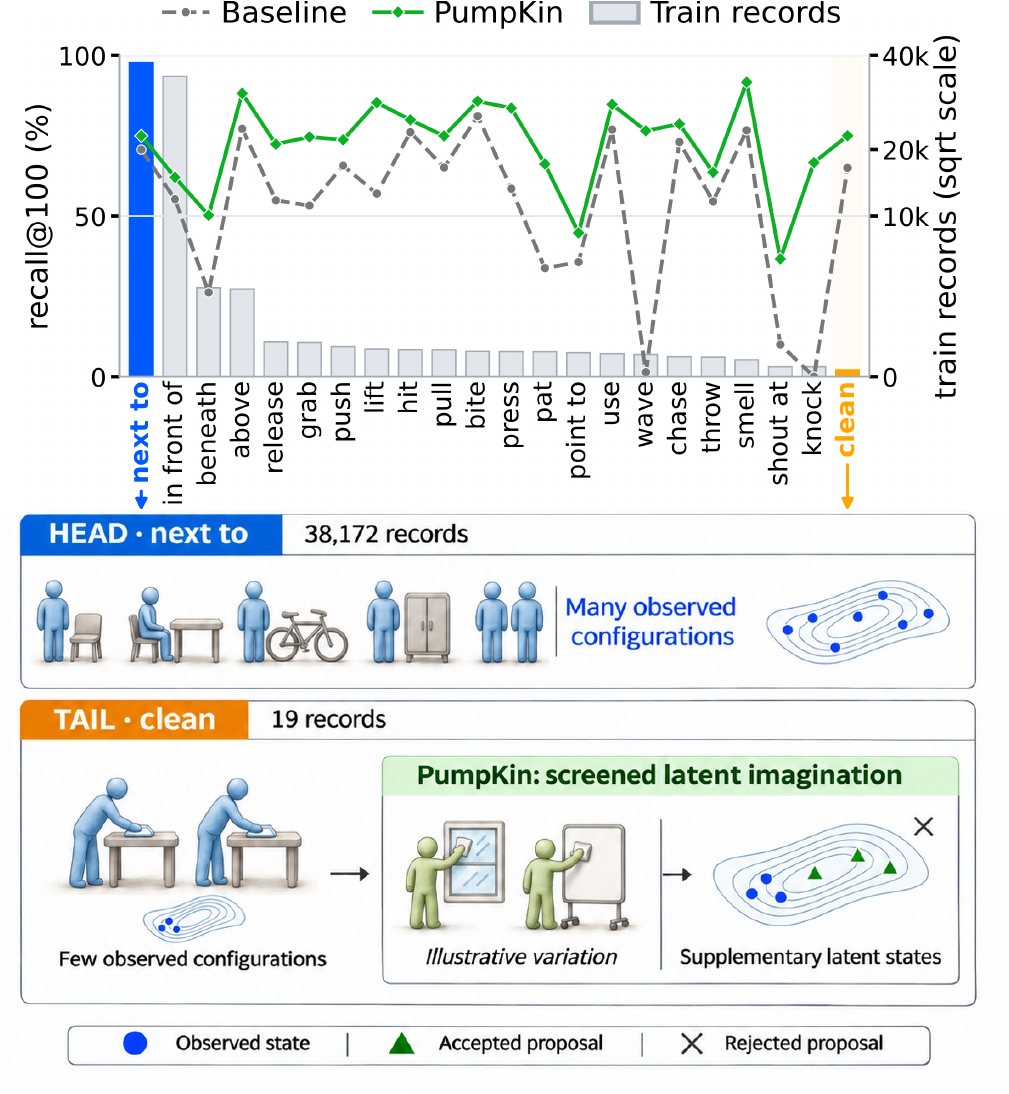}
\vspace{-6mm}
\caption{
\textbf{Class-prior imbalance and limited within-class estimation precision pose distinct challenges for long-tail VidSGG.} \textit{Top:} Training relation counts (square-root scale) and predicate-wise Recall@100 compare RelateAnything~\cite{neau2026relateanything} with \PumpKin{}, highlighting the head predicate \textit{next to} and the tail predicate \textit{clean}. \textit{Bottom:} Reweighting adjusts observed examples' contributions (\BlueCircle{}) but cannot supply missing configurations. \PumpKin{} adds imagined latent states screened for relation support (\GreenTriangle{}), extending coverage beyond the sampled real reference bank, \eg, cleaning horizontal versus vertical surfaces. Pictograms represent conceptual states, \textit{not synthesized frames} \textbf{(Best viewed in color)}.
}
\vspace{-8mm}
\label{fig:importance_coverage}
\end{figure}

Video scene graph generation (VidSGG) represents a video through objects and their evolving relationships, providing a structured description of interactions over time~\cite{yang2023pvsg, li2026segpvsg, peddi2025impartail, yang2025fdsg, cong2021sttran, nguyen2025hyperglm}. 
Reliable relation prediction requires distinguishing both common relations and infrequent interactions.  However, relation annotations follow a long-tailed distribution (cf. Fig.~\ref{fig:importance_coverage}), and prior work has identified spatio-temporal conditional biases that limit generalization in VidSGG~\cite{xu2022meta}. 
This raises a central question: 
\emph{how can a model learn the range of states that express a rare relation when only a few examples of that relation are annotated?}

A natural response is to give rare relations greater influence during learning.
Class balancing and prior correction provide principled ways to adjust class contributions under imbalance~\cite{ren2020balanced,menon2021logit}. 
However, equal importance does not ensure equally informative observations. 
A relation can occur across different object configurations, motion patterns, and interaction phases, of which a small training sample may represent only a limited subset. 
Reweighting these examples changes their contribution to the objective without adding observations of the missing variations. 
For example, upweighting observed instances of \textit{``clean''} involving horizontal wiping does not add examples of vertical cleaning with different arm motions. (cf.~Fig.~\ref{fig:importance_coverage}).
Such correction can enhance generalization, while uncertainty about the relation's broader variability remains.
This illustrates a distinction between \textit{class-prior importance}, the weight a predicate receives in the target risk, and \textit{within-class estimation precision}, how precisely its observed states allow us to estimate its conditional loss. 
Sec.~\ref{sec:learning} formalizes this distinction through a balanced target risk.

Could another predicate supply some of the missing motion? Prior work has explored transferring variation across examples~\cite{yin2019feature,knyazev2021generative,jin2023context,li2026segpvsg}. 
In video, a throw might begin with an upward sweep of the arm, a motion also used to wipe a vertical surface. We call this shared pattern of how interactions unfold \textit{dynamical kinship}.
Building on predictive representation learning~\cite{bardes2024revisiting, assran2025vjepa2}, we learn a shared latent dynamics model that represents this structure through a \textit{predictive kinship distribution} over future interactive states.
We hypothesize that sampling this distribution from sparsely observed relation histories can supply useful variation through \textit{imagined states}.
Only part of the motion may transfer. An upward sweep that maintains contact with the surface is consistent with wiping, whereas one that carries the hand away may end the interaction.
This motivates our analysis of screening imagined states for compatibility with the intended predicate.

Guided by this analysis, we introduce \PumpKin{}, which exploits dynamical kinship to supplement sparse predicates and refine relation predictions (cf.~Fig.~\ref{fig:framework}).
Its shared dynamics model learns the predictive kinship distribution and supports two complementary components.
\textit{Predictive supplementation via imagined proposals} (\Pump{}) draws on this distribution to generate imagined interaction states from observed relation histories, concentrates proposals where training evidence is limited, and screens them for compatibility with the intended relation. 
\textit{Kinship-guided inference nudging} (\Kin{}) draws on predictive kinship to refine relation predictions through bounded score corrections informed by forecast changes in predicate evidence.
These corrections depend on the current prediction and relation frequency, regulating the influence of imperfect imaginations.
Together, \Pump{} and \Kin{} use shared interaction dynamics to enrich training evidence and inform inference without synthesizing videos.
Experiments on PVSG~\cite{yang2023pvsg} and SVG2~\cite{gao2026svg2} demonstrate that \PumpKin{} improves VidSGG under a supplied-track protocol, yielding gains in both temporal relation localization and frame-level relation prediction, with larger improvements for tail predicates.

\noindent\textbf{Contributions of this Work.} This work has three main contributions. 
First, we distinguish class-prior correction from learning the interaction variation of sparsely observed predicates through a balanced-risk formulation. We analyze the discrepancy introduced by imagined states and identify conditions under which selective retention suppresses relation-incompatible proposals. Second, \PumpKin{} is presented to capture dynamical kinship, \ie shared patterns of interaction-state evolution across predicates, through a predictive latent distribution. \Pump{} uses this distribution to supplement sparse training observations with screened imagined states, while \Kin{} uses predictive kinship to make bounded refinements at inference. Finally, we show improved VidSGG on PVSG and SVG2 under a supplied-track protocol, with larger gains in temporal relation localization and frame-level relation prediction for tail predicates. Ablations show that \Pump{} drives the improvements and that \Kin{} further improves the overall performance.
\vspace{-2mm}
\section{Related Work}
\label{sec:related-work}

\noindent\textbf{VidSGG and Temporal Modeling.}
Building on image SGG~\cite{xu2017imp,zellers2018motifnet,yang2018graphrcnn,tang2019vctree}, VidSGG models how relations between objects change over time.
ActionGenome~\cite{ji2020actiongenome} represents actions as sequences of scene graphs, while PVSG~\cite{yang2023pvsg} grounds temporally localized relations in panoptic masks.
Temporal models~\cite{cong2021sttran,nguyen2024hig,nguyen2024cyclo} capture these dynamics through spatiotemporal attention, hierarchical graphs, and cyclic connections across frames.
Weakly supervised approaches~\cite{chen2022pla,kim2025nlvsgg,xu2025trkt,kang2026paws} learn video relations from sparse annotations.
Other VidSGG methods explore motion-aware contrastive learning~\cite{nguyen2025motion}, higher-order interactions~\cite{nguyen2025hyperglm}, and object-centric representations~\cite{le2026uno}.
Beyond video, 4D panoptic SGG grounds relations in evolving 3D scenes, and universal SGG combines evidence across modalities~\cite{wu2025learning4d,wu2025universal}.
TRaSER~\cite{gao2026svg2} scales video-graph supervision for trajectory-aligned VLM prediction, while SceneGraphVLM~\cite{makarov2026scenegraphvlm} studies hallucination-aware training.
Our work focuses on learning sparsely observed interaction distributions for balanced recognition in video.

\vspace{1mm}
\noindent\textbf{Long-tailed Recognition and Relation Augmentation.}
Class-balanced loss, Balanced Softmax, and logit adjustment~\cite{cui2019classbalanced,ren2020balanced,menon2021logit} correct class-frequency imbalance.
For video graphs, TEMPURA~\cite{nag2023tempura}, VISA~\cite{li2025visa}, and ImparTail~\cite{peddi2025impartail} address uncertainty, visual-semantic biases, and training imbalance.
FReMuRe~\cite{li2026fremure} combines frequency-aware branches with distributional classifiers.
Knowledge transfer and relation augmentation~\cite{he2020borrowing,knyazev2021generative,jin2023context} enrich training beyond loss correction.
More recently, MCFA~\cite{li2026mcfa} expands triplet diversity through feature and image augmentation, while AMCA-SGG~\cite{fan2026amca} models intra-class semantic heterogeneity using adaptive prototypes.
SegPVSG~\cite{li2026segpvsg} combines temporal focusing with generated video segments for rare relations.
Building on these precedents, our approach uses shared latent temporal dynamics to expand interaction representations without synthesizing videos, and world-conditioned evidence to weight training examples within a class-balanced objective.

\vspace{1mm}
\noindent\textbf{Predictive Representations and Model-based Learning.}
V-JEPA and V-JEPA~2.1~\cite{bardes2024vjepa,mur2026vjepa21} learn predictive video representations, while Image World Models~\cite{garrido2024iwm} model conditioned latent transformations.
SceneSayer~\cite{peddi2024scenesayer} anticipates relational dynamics with neural differential equations; FDSG~\cite{yang2025fdsg} forecasts entities and relations and integrates forecasted information into observed-frame predictions.
These precedents establish latent prediction and forecast-assisted recognition, but do not by themselves establish benefits for balanced recognition.
Model-based policy optimization~\cite{janner2019mbpo} studies the tradeoff between simulated experience and model bias, motivating selective use of imagined states.
Our contribution focuses on using them for balanced temporal relation learning.

\vspace{-2mm}
\section{Learning with Imagined States}
\label{sec:learning}

Given a video $\mathcal V$ and ground-truth object tracks $\mathcal T$ supplied by the dataset annotations, we predict which predicates hold for each ordered candidate pair $(i,j)$, $i\ne j$, and when.
At time $t$, an encoder combines features from tracks $\mathcal T^{(i)}$ and $\mathcal T^{(j)}$ to form the observed pair state $z_t^{ij}\in\mathcal Z$. The predictor outputs $\mathbf p_t^{ij}=f_\theta(z_t^{ij})\in[0,1]^C$, where each entry gives the probability that the corresponding predicate holds at time $t$.
An \emph{imagined state} is a pair representation generated from an observed pair history using learned dynamics.
We examine balanced risk in the long tail (Sec.~\ref{sec:learning:target}), introduce shared dynamics (Sec.~\ref{sec:learning:dynamics}), and analyze imagination mismatch and screening (Secs.~\ref{sec:learning:imagination}--\ref{sec:learning:retention}).


\subsection{Balanced Risk in the Long Tail}
\label{sec:learning:target}

We analyze positive predicate occurrences $(Y,Z)$, where $Y$ is the predicate and $Z$ is the pair state. For each observed pair state $z$ and each positive predicate $y$ it carries, we count $(y,z)$ as one predicate occurrence. Let $\pi_y{=}P(Y{=}y){>}0$ be the frequency of predicate $y$ among positive occurrences, and let $P_y$ be the distribution of pair states given $Y{=}y$. Then the joint distribution is $P(y,dz)=\pi_y P_y(dz)$.

Given positive loss $\ell_\theta$, let $r_y(\theta)=\mathbb E_{Z\sim P_y}[\ell_\theta(Z,y)]$ denote the conditional risk. The population and balanced risks differ in the weight assigned to each predicate as follows,
\vspace{-2mm}
\begin{equation}
\vspace{-2mm}
 R(\theta)=\sum_{y=1}^C \pi_y r_y(\theta),
 \qquad
 R^\star(\theta)=\frac{1}{C}\sum_{y=1}^C r_y(\theta).
 \label{eq:balanced-risk}
\end{equation}
The balanced target replaces $\pi_y$ with $1/C$ while preserving each $P_y$. With known priors, inverse-prior weighting therefore gives
\vspace{-1mm}
\begin{equation}
\vspace{-1mm}
 R^\star(\theta)
 =\mathbb E_P\!\left[\frac{\ell_\theta(Z,Y)}{C\pi_Y}\right].
 \label{eq:prior-reweighting}
\end{equation}
\emph{Prior correction does not imply equal within-class estimation precision.}
Even with known priors, each $r_y(\theta)$ must be estimated from the $n_y>0$ states observed for predicate $y$. Let $\widehat P_y=n_y^{\textrm{-}1}\sum_{i=1}^{n_y}\delta_{Z_{y,i}}$ be their empirical distribution and $\widehat r_y(\theta)=\mathbb E_{\widehat P_y}[\ell_\theta(Z,y)]$. $\theta$ is fixed independently of these observations. If, conditional on $n_y$, the states are independent draws from $P_y$ with finite loss variance $\sigma_y^2(\theta)$, then
\vspace{-2mm}
\begin{equation}
\vspace{-2mm}
 \mathbb E[\widehat r_y(\theta)]=r_y(\theta),
 \quad
 \operatorname{Var}[\widehat r_y(\theta)]
 =\frac{\sigma_y^2(\theta)}{n_y}.
 \label{eq:conditional-risk-variance}
\end{equation}
Thus, at comparable loss variance, fewer observations yield a less precise estimate of conditional risk.

This motivates the question we examine next: can \emph{dynamical kinship}, the shared patterns in how interaction states evolve across predicates, supply plausible additional states for a rarely observed predicate?


\subsection{Shared Dynamics Across Predicates}
\label{sec:learning:dynamics}

Video offers a source of additional variation through \emph{dynamical kinship}: patterns of state evolution shared across predicates.
Our hypothesis is that transitions observed under other predicates can supply plausible continuations for a rarely observed interaction.
We select an observed transition whose future state is positive for $y$ and draw a forecast from shared dynamics $q_\phi$ given the pair history, context, and horizon.
Moving the seed state toward this forecast yields an imagined state $\tilde z\in\mathcal Z$ (Sec.~\ref{sec:method:pump}).
This procedure induces the proposal distribution $M_{\phi,y}$. Seed selection supplies the intended predicate $y$, but the generated continuation may be incompatible with it.


\subsection{When Imagined States Help}
\label{sec:learning:imagination}

Dynamics-based imagination changes the distribution of states \emph{within} $y$. 
To isolate the effect of imagination within each predicate, we fix its outer risk weight at $1/C$. 
Within class $y$, we assign weight $\alpha_y\in[0,1]$ to proposals drawn from $M_{\phi,y}$ and the remaining weight to observed states drawn from $\widehat P_y$. Both distributions are compared to the population target $P_y$.
\begin{align}
 \tilde P_y &:= (1-\alpha_y)\widehat P_y+\alpha_y M_{\phi,y},\\
 \tilde R(\theta)&:=\frac1C\sum_{y=1}^C\mathbb E_{\tilde P_y}[\ell_\theta(Z,y)].
\end{align}
\begin{proposition}{Imagination Mixture Risk Discrepancy}{risk-discrepancy}
Assume that $\ell_\theta(\cdot,y)$ is measurable and
integrable under $P_y$, $\widehat P_y$, and $M_{\phi,y}$
for every class $y$.
Let
\[
\begin{aligned}
\epsilon_y(\theta)
&:=\left|\widehat r_y(\theta)-r_y(\theta)\right|,\\
d_y(\theta)
&:=\left|
\mathbb E_{M_{\phi,y}}[\ell_\theta(Z,y)]
-r_y(\theta)
\right|
\end{aligned}
\]
denote the empirical and imagined conditional-risk
discrepancies, respectively.
For every such predictor $\theta$,
\begin{equation}
\begin{aligned}
\left|\tilde R(\theta){-}R^\star(\theta)\right|
\leq \frac{1}{C}\sum_{y=1}^{C}
\Big[
(1{-}\alpha_y)\epsilon_y(\theta)
+\alpha_y d_y(\theta)
\Big].
\end{aligned}
\label{eq:imagination-discrepancy}
\end{equation}
\end{proposition}

Increasing $\alpha_y$ tightens the classwise term in Eq.~\eqref{eq:imagination-discrepancy} when $d_y(\theta)<\epsilon_y(\theta)$, that is, when imagined states reproduce the population conditional loss more closely than the observed sample does.
This condition concerns an upper bound on risk discrepancy (proof in Appendix~\ref{app:risk-discrepancy}). It motivates assessing which proposals should contribute to training.


\subsection{Screening Imagined States}
\label{sec:learning:retention}

It is important to reduce the influence of mismatched proposals while preserving variation among valid ones.
Assuming valid proposals follow the population conditional \(P_y\), we model the unscreened proposals as a Huber contamination mixture~\cite{huber1964robust} as
\begin{equation}
M_{\phi,y}=(1-\eta_y)P_y+\eta_y Q_y,
\qquad \eta_y\in(0,1),
\label{eq:imagination-contamination}
\end{equation}
where $Q_y$ is the distribution of mismatched proposals.
\begin{observation}{Preferential retention reduces contamination}{1}
Let $a_y:\mathcal Z\to[0,1]$ be a measurable retention
weight, with
$\rho_{P,y}=\mathbb E_{P_y}[a_y(Z)]$ and
$\rho_{Q,y}=\mathbb E_{Q_y}[a_y(Z)]$.
For positive mean retention, the weighted proposal
\begin{equation}
M_{\phi,y}^{a}(dz)
=
\frac{a_y(z)M_{\phi,y}(dz)}
{\mathbb E_{M_{\phi,y}}[a_y(Z)]}
\label{eq:weighted-imagination}
\end{equation}
has contamination proportion
\begin{equation}
\eta_y^{a}
=
\frac{\eta_y\rho_{Q,y}}
{(1-\eta_y)\rho_{P,y}+\eta_y\rho_{Q,y}},
\label{eq:weighted-contamination}
\end{equation}
which satisfies
\begin{equation}
\eta_y^{a}<\eta_y
\iff \rho_{Q,y}<\rho_{P,y}.
\label{eq:plausibility-retention}
\end{equation}
\end{observation}

Even if screening satisfies Obs.~\ref{obs:1}, it may exclude unfamiliar but valid states.
For $\rho_{P,y}>0$, the retained target component is $P_y^a(dz)=a_y(z)P_y(dz)/\rho_{P,y}$.
Its total variation distance $\delta_y^a:=\operatorname{TV}(P_y^a,P_y)$ measures how much screening distorts within-class variation.

\begin{observation}{Contamination reduction versus valid-variation distortion}{2}
The weighted imagination distribution satisfies
\begin{equation}
\operatorname{TV}(M_{\phi,y}^{a},P_y)
\leq
\underbrace{\eta_y^{a}}_{
    \substack{\text{remaining}\\\text{contamination}}
}
+
\underbrace{(1-\eta_y^{a})\delta_y^{a}}_{
    \substack{\text{distortion of}\\\text{valid variation}}
}.
\label{eq:weighted-imagination-discrepancy}
\end{equation}
Since $\operatorname{TV}(M_{\phi,y},P_y)\leq\eta_y$,
a sufficient condition for tightening the conservative
upper bound is
\begin{equation}
\eta_y^{a}+(1-\eta_y^{a})\delta_y^{a}<\eta_y.
\label{eq:screening-improvement-condition}
\end{equation}
\end{observation}

In the wiping example, a screen that favors familiar horizontal motions may downweight both a hand moving away from the surface and a valid vertical wipe. The first reduces contamination. The second makes horizontal wipes more prominent among the retained valid states, distorting the variation that imagination was meant to supply.

For a bounded loss $0\leq\ell_\theta\leq L$, the imagined conditional-risk discrepancy after screening is at most $L\,\operatorname{TV}(M_{\phi,y}^a,P_y)$.
Thus Eq.~\eqref{eq:screening-improvement-condition} tightens the conservative bound when reduced contamination outweighs distortion of valid variation.
Appendices~\ref{app:risk-discrepancy} and~\ref{app:plausibility-derivations} give the derivations, and Appendix~\ref{app:effective-sample-size} discusses the finite-sample cost of filtering.
\Pump{} implements these two steps: shared dynamics generate proposals from predicate-specific seeds, and a relation-conditioned screen determines which proposals supervise the adapter (Sec.~\ref{sec:method:pump}).

\begin{figure*}[t]
    \centering
    \includegraphics[width=\linewidth]{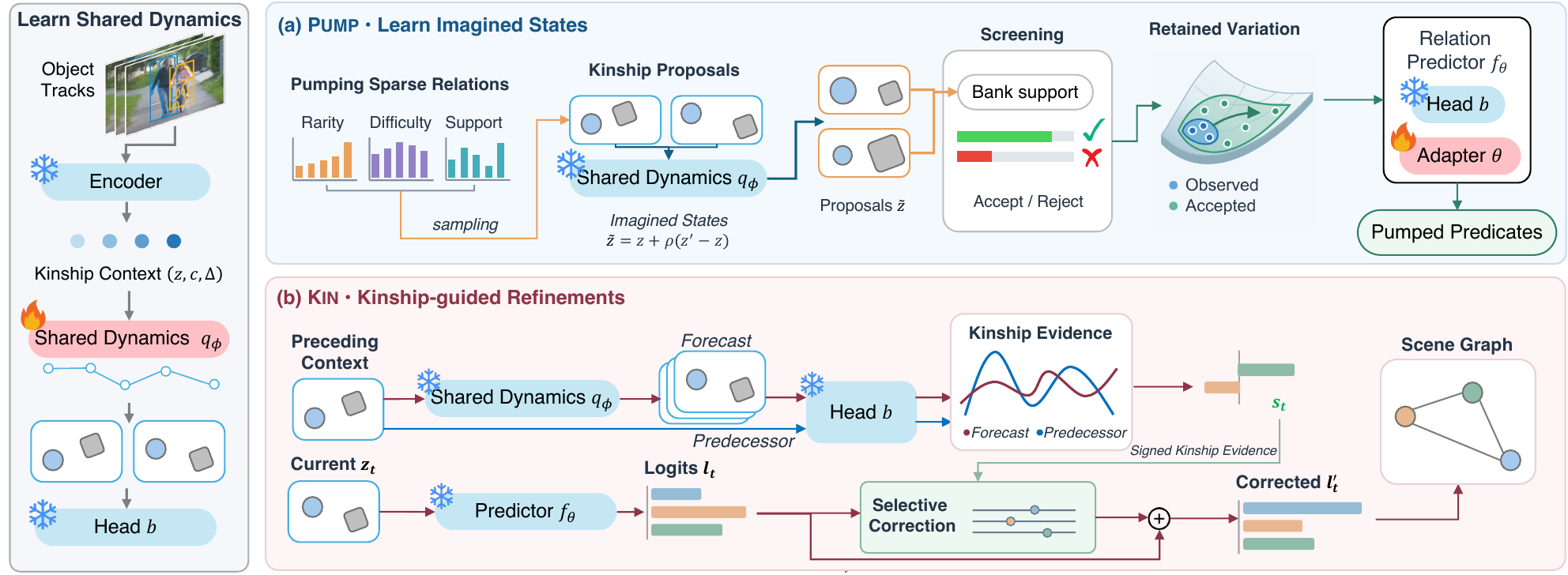}
   \caption{
\textbf{Overview of \PumpKin{}.}
A frozen encoder extracts subject--object interaction states to train the shared dynamics model $q_\phi$, which is then frozen.
\textbf{\Pump{}} supplements sparse observations with relation-compatible imagined states, updating only the residual adapter $\theta$.
\textbf{\Kin{}} compares forecast and predecessor probabilities to derive kinship evidence, then uses confidence, rarity, and eligibility to bound logit corrections before pair-score fusion and ranking.
}
\vspace{-4mm}
    \label{fig:framework}
\end{figure*}
\section{Our Proposed Method: \PumpKin{}}
\label{sec:method}

Sec.~\ref{sec:learning:target} distinguishes a predicate's weight in the objective from the variation represented by its observed states. \PumpKin{} uses \emph{dynamical kinship} to learn from sparse evidence for rare predicates. A model trained on transitions across predicates can forecast how a given pair interaction might unfold.
We describe the shared dynamics model first (Sec.~\ref{sec:method:dynamics}).
During training, \Pump{} draws candidate states from these dynamics and screens them for the intended predicate (Sec.~\ref{sec:method:pump}). At inference, \Kin{} uses forecast changes in predicate evidence to make bounded adjustments to current scores (Sec.~\ref{sec:method:kin}).
Sec.~\ref{sec:method:training} summarizes training and inference. Fig.~\ref{fig:framework} shows the pipeline.

\subsection{Learning the Predictive Kinship Distribution}
\label{sec:method:dynamics}

For each ordered candidate track pair defined in Sec.~\ref{sec:learning}, a frozen encoder \(\mathcal E\) extracts latent interaction states \(z_t^{ij}\in\mathcal Z\subseteq\mathbb R^d\) encoding visual and temporal context.
We omit pair indices below.
The predictor \(f_\theta\) combines a frozen vocabulary head \(b\) with a trainable residual adapter to produce predicate probabilities.

We learn shared latent dynamics from observed pair transitions.
Given a history \(h_t = (z_{t-H+1},\dots,z_t)\), pair context \(c_t\), and horizon \(\Delta\), the world model parameterizes a \textit{predictive kinship distribution} \(q_\phi(z'\mid h_t,c_t,\Delta)\) over future interaction states.
Its parameters are shared across predicates and are not conditioned on relation labels.
Relation annotations instead determine admissible training transitions. 
Let \(\mathcal T\) be their empirical distribution, restricted to observed transitions within an annotated relation segment.
We optimize
\begin{equation}
 \mathcal L_{\mathrm{dyn}}(\phi)
 =-\mathbb E_{\mathcal T}
 \log q_\phi(z_{t+\Delta}\mid h_t,c_t,\Delta),
 \label{eq:dynamics-objective}
\end{equation}
where future targets are extracted by the frozen encoder \(\mathcal E\).

Although the dynamics are label-agnostic, relation-specific seed selection induces class-conditional imagination.
This allows \Pump{} to exploit \textit{dynamical kinship} across predicates to supplement sparsely observed interactions.
%
%

\subsection{\Pump{}: Training with Screened Imagination}
\label{sec:method:pump}

\Pump{} allocates proposals to rare predicates, then screens each proposal before using it to train the adapter. Allocation determines where to seek additional states. Screening addresses the proposal mismatch analyzed in Sec.~\ref{sec:learning:imagination}.

\paragraph{Pumping sparse predicates}
A finite imagination budget should prioritize predicates with scarce observations, poor prediction, and weak local support. \emph{Rarity} captures limited positive evidence and potentially imprecise conditional estimation (Eq.~\eqref{eq:conditional-risk-variance}). \emph{Difficulty} captures the frozen predictor's errors on observed positives. \emph{Support sparsity} captures positive states distant from other positive references. These signals are complementary: equally rare predicates may differ in prediction difficulty, and equally difficult predicates may occupy compact or weakly supported neighborhoods.

Let \(\mathcal D_y\) contain observed target states \(z_{t+\Delta}\) positive for predicate \(y\) across eligible training transitions; each state may have multiple positive labels. Write $n_y=\lvert\mathcal D_y\rvert$, $\mathcal Y_{\mathrm{obs}}=\{y:n_y>0\}$, and $n_{\max}=\max_{y\in\mathcal Y_{\mathrm{obs}}}n_y$.
Motivated by class-frequency reweighting \cite{cui2019classbalanced}, we score rarity using logarithmically compressed inverse frequency and difficulty using the mean focal modulating factor with exponent two \cite{lin2017focal}:
\begin{equation}
\begin{aligned}
s_y^{\mathrm{rare}}
&=\log\!\left(1+\frac{n_{\max}}{n_y}\right), \\
s_y^{\mathrm{diff}}
&=\frac{1}{\lvert \mathcal Q_y \rvert}
\sum_{z\in\mathcal Q_y}
\bigl(1-\sigma(b_y(z))\bigr)^2.
\end{aligned}
\label{eq:pump-scores}
\end{equation}
Here, \(\emptyset\neq\mathcal Q_y\subseteq\mathcal D_y\) contains positive query states, and \(b_y(z)\) is the frozen vocabulary logit for \(y\).
Focal weighting emphasizes poorly recognized positives but ignores their geometric support. Motivated by nearest-reference coverage in  \cite{sener2018active}, we measure support sparsity as
\begin{equation}
s_y^{\mathrm{supp}}
=
\frac{1}{\lvert\mathcal Q_y\rvert}
\sum_{z\in\mathcal Q_y}
\min_{r\in\mathcal R_y} d(z,r),
\label{eq:pump-coverage}
\end{equation}
where \(\mathcal R_y\) is a nonempty positive reference set excluding trivial self-matches, and \(d(\cdot,\cdot)\) is a latent-space distance.
Larger $s_y^{\mathrm{supp}}$ indicates weaker local support among observed positives, not unobserved population coverage.

We combine these signals to allocate proposals across observed predicates:
\begin{equation}
\begin{aligned}
w_y =
s_y^{\mathrm{rare}}
s_y^{\mathrm{diff}}
s_y^{\mathrm{supp}}, \\
P_{\mathrm{alloc}}(y)
= \frac{w_y}{\sum_{c\in\mathcal Y_{\mathrm{obs}}}w_c}.
\end{aligned}
\label{eq:pump-allocation}
\end{equation}
The product prioritizes predicates where scarcity, difficulty, and weak support coincide. It is a heuristic motivated by conditional estimation, not an estimate of the discrepancy in Prop.~\ref{prop:risk-discrepancy}. We mix $P_{\mathrm{alloc}}$ with uniform sampling over eligible relation intervals for broader exploration. Appendix~\ref{app:experimental-details} specifies clipping and fallback rules.

\paragraph{Generating kinship proposals}
For a selected predicate $y$, we sample an observed transition whose future state is positive for $y$. Given its history $h_i$, pair context $c_i$, horizon $\Delta_i$, and seed state $z_i$, we draw from the learned predictive kinship distribution and form a \emph{kinship proposal}:
\begin{equation}
\begin{aligned}
z_i' &\sim
q_\phi(\cdot\mid h_i,c_i,\Delta_i),\\
\tilde z_i
&=z_i+\rho(z_i'-z_i),
\qquad 0<\rho\leq1.
\end{aligned}
\label{eq:pump-generation}
\end{equation}
The factor $\rho$ controls displacement toward the sampled forecast. For a given $y$, seed selection, sampling from $q_\phi$, and displacement scaling induce the proposal distribution $M_{\phi,y}$ in Sec.~\ref{sec:learning:imagination}. The forecast may move the pair state away from configurations compatible with $y$, motivating the screening.

\paragraph{Screening for relation compatibility}
A dynamically plausible forecast may be incompatible with its intended relation. We therefore screen proposals against a bank of predicate-annotated observed states. A relation-conditioned score $r_{y_i}^{\mathrm{sup}}$ measures support for the intended predicate, yielding the acceptance decision 
\(
A_i =
\mathbb I\!\left[
r_{y_i}^{\mathrm{sup}}(\tilde z_i)
\geq \kappa_{y_i}
\right],
\)
where $\kappa_y$ is the acceptance threshold. With $a_y(z)=\mathbb I[r_y^{\mathrm{sup}}(z)\geq\kappa_y]$, the retained proposal distribution is
\begin{equation}
M_{\phi,y}^{a}(dz)
=\frac
{a_y(z)M_{\phi,y}(dz)}
{\mathbb E_{M_{\phi,y}}[a_y(Z)]}
,
\label{eq:pump-retained-distribution}
\end{equation}
provided the denominator is positive. A stricter support threshold can also exclude valid states in poorly represented regions of the bank, the distortion identified in Obs.~\ref{obs:2}. Appendix~\ref{app:experimental-details} specifies the support score and acceptance rules; Appendix~\ref{app:relative-screening} derives the marginal retention weight for seed-dependent relative acceptance.

\paragraph{Training the adapter for pumped predicates}
Retained proposals supplement observed evidence through positive-only supervision, producing the \emph{pumped predicates}. We supervise only the intended predicate, leaving other labels unspecified. For $B$ proposals,
\begin{equation}
\mathcal L_{\mathrm{pump}}
=
\frac{
\sum_{i=1}^{B}
A_i\zeta
(-l_{\theta,y_i}(\tilde z_i))
}{
\max(1,\sum_{i=1}^{B}A_i)
},
\label{eq:pump-loss}
\end{equation}
where $\zeta$ is softplus, $l_{\theta,y_i}$ is the adapted relation logit, and $A_i$ is the screening decision. The loss averages over accepted proposals and is zero if none are accepted. Imagined states and acceptance decisions are detached, so only the residual adapter is trained. Sec.~\ref{sec:method:training} combines this loss with observed-state supervision and logit regularization.


\begin{table*}[t]
    \centering
    \caption{\textbf{Supplied-track temporal relation localization on PVSG and SVG2-V.} $\dagger$ rows follow released protocols for context.}
    \label{tab:temporal-main}
    \resizebox{0.85\linewidth}{!}{
    \begin{tabular}{llcccccc}
    \toprule[1pt]
    & \multirow{2}{*}{\textbf{Method}} & \multicolumn{3}{c}{\textbf{vIoU=0.5}} & \multicolumn{3}{c}{\textbf{vIoU=0.1}} \\
    \cmidrule(r){3-5} \cmidrule{6-8}
    &  & R/mR@20 & R/mR@50 & R/mR@100 & R/mR@20 & R/mR@50 & R/mR@100 \\
     \midrule
    \multirow{7}{*}{\rotatebox[origin=c]{90}{\textit{PVSG}}} & OpenPVSG IPS+T$^{\dagger}$ & 9.43 / 6.40 & 17.87 / 10.27 & 24.75 / 11.68 & 13.54 / 9.23 & 24.97 / 14.84 & 34.85 / 18.38 \\
    & OpenPVSG VPS$^{\dagger}$ & 7.10 / 5.09 & 14.21 / 7.77 & 20.31 / 10.48 & 10.32 / 7.85 & 21.31 / 13.14 & 30.19 / 17.22 \\
    & SegPVSG IPS+T$^{\dagger}$ & 5.77 / 2.94 & 10.32 / 6.20 & 15.32 / 10.55 & 10.43 / 7.18 & 18.53 / 13.78 & 26.64 / 20.77 \\
    & SegPVSG VPS$^{\dagger}$ & 6.10 / 5.16 & 10.88 / 7.96 & 18.31 / 10.60 & 10.32 / 10.89 & 18.20 / 15.83 & 30.08 / 21.73 \\
    & UNO (R50)$^{\dagger}$ & 8.55 / 2.31 & 14.54 / 4.21 & 19.98 / 6.98 & 11.65 / 3.04 & 20.87 / 6.48 & 29.30 / 10.28 \\
    \cmidrule{2-8}
    & RelateAnything & 17.54 / 11.88 & 26.53 / 16.98 & 32.52 / 20.27 & 26.19 / 20.57 & 39.51 / 32.83 & 49.94 / 41.28 \\
    & \hlcell \textbf{\PumpKin{} (ours)} & \hlcell \textbf{19.20} / \textbf{14.18} & \hlcell \textbf{28.56} / \textbf{19.55} & \hlcell \textbf{35.00} / \textbf{22.87} & \hlcell \textbf{29.30} / \textbf{27.27} & \hlcell \textbf{43.77} / \textbf{40.36} & \hlcell \textbf{54.27} / \textbf{47.41} \\
    \midrule
    \multirow{7}{*}{\rotatebox[origin=c]{90}{\textit{SVG2-V}}} & OpenPVSG IPS+T$^{\dagger}$ & 8.66 / 17.15 & 19.50 / 21.03 & 32.18 / 23.68 & 11.90 / 31.24 & 26.71 / 38.45 & 43.41 / 42.74 \\
    & OpenPVSG VPS$^{\dagger}$ & 12.46 / 17.60 & 24.67 / 21.91 & 33.45 / 24.45 & 16.58 / 27.07 & 34.39 / 35.11 & 47.85 / 40.95 \\
    & SegPVSG IPS+T$^{\dagger}$ & 6.81 / 17.52 & 15.12 / 22.38 & 25.89 / 26.71 & 9.51 / 33.39 & 20.99 / 43.91 & 35.85 / 52.57 \\
    & SegPVSG VPS$^{\dagger}$ & 6.54 / 17.89 & 14.27 / 23.46 & 24.54 / 27.14 & 9.01 / 33.65 & 20.04 / 45.40 & 34.30 / 53.91 \\
    & UNO (R50)$^{\dagger}$ & 9.81 / 16.88	& 18.84 / 21.36	& 28.54 / 24.59  & 12.24 / 30.38	& 24.10 / 39.71	& 36.68 / 46.56 \\
    \cmidrule{2-8}
    & RelateAnything & 12.32 / 14.57 & 20.87 / 18.88 & 27.73 / 22.08 & 16.25 / 19.96 & 29.24 / 27.57 & 40.54 / 36.44 \\
    & \hlcell \textbf{\PumpKin{} (ours)} & \hlcell \textbf{14.85} / \textbf{19.21} & \hlcell\textbf{25.48} / \textbf{25.07} & \hlcell\textbf{33.53} / \textbf{28.65} & \hlcell\textbf{19.62} / \textbf{34.53} & \hlcell\textbf{34.92} / \textbf{46.26} & \hlcell\textbf{47.94} / \textbf{54.14} \\\bottomrule[1pt]
    \end{tabular}
    }
    \end{table*}

\subsection{\Kin{}: Refining Predictions at Inference}
\label{sec:method:kin}

%

At inference, \Kin{} uses dynamical kinship to interpret the current observation. 
Consider a \textit{person} holding a \textit{rag} against a surface. 
The current pair state may support both \textit{holding} and \textit{cleaning}. 
From the preceding pair history, the shared dynamics model forecasts plausible states at the current time. 
If these forecasts support \textit{cleaning} more strongly than the preceding state did, the recent motion provides evidence that \textit{cleaning} is becoming more likely, even if a single frame leaves the action ambiguous. 
\Kin{} measures this change separately for each predicate and uses it to make a bounded adjustment to the score from the observed current state. 
Because the dynamics are learned across predicates, this evidence can inform a rare relation even when few transitions were annotated with that label.

\paragraph{Predictive kinship evidence}
For a current pair state $z_t$, we generate $M$ first-horizon forecasts from the pair's preceding context using the frozen kinship world model \(q_\phi\).
We compare predicted and observed predicate evidence \(
\tilde u_{t,y}
=\frac{1}{M}\sum_{m=1}^{M}
\sigma\!\left(b_y(\tilde z_t^{(m)})\right),
u_{t-1,y}
=\sigma\!\left(b_y(z_{t-1})\right),
\)
where $b_y$ is the frozen vocabulary head shared with \Pump{}. 
The log-odds difference between the forecast and the predecessor
defines \textit{signed kinship evidence}:
\begin{equation}
    s_{t,y}
    =
    \tanh\!\left[
        \beta\left(
        \operatorname{logit}(\tilde u_{t,y})
        -
        \operatorname{logit}(u_{t-1,y})
        \right)
    \right],
    \label{eq:temporal-contrast}
\end{equation}
where $\beta>0$ controls the sensitivity of the kinship evidence signal.
The sign of $s_{t,y}$ indicates whether the world model predicts strengthening/weakening evidence for relation $y$.

\paragraph{Selective logit correction}
\Kin{} adjusts predictive influence according to
the current relation confidence and empirical
class frequency.
Let $p_{t,y}=\sigma(l_{\theta,y}(z_t))$
denote the current adapter probability and
$\hat\pi_y$ the smoothed training frequency.
We define 
\(
f_{t,y}
= \left|p_{t,y}-\mathbf{1} [s_{t,y}\geq 0]\right|^\gamma
\) and \(
R_y=-\log\hat\pi_y.
\)
Inspired by \cite{lin2017focal}, the factor $f_{t,y}$ emphasizes predictive evidence that contrasts with the current prediction, while $R_y$ assigns greater weight to infrequent relations.

We incorporate these factors through a bounded
residual correction to the relation logit:
\begin{equation}
l'_{t,y}
=
l_{\theta,y}(z_t)
+
m_y\,
\operatorname{clip}_{[-\xi,\xi]}\!\left(
\tau f_{t,y}R_y s_{t,y}
\right),
\label{eq:kin-activation}
\end{equation}
where $\tau$ controls correction strength,
$\xi$ limits its magnitude,
$\gamma$ governs confidence-dependent
focusing, and $m_y$ specifies
predicate eligibility.

\subsection{Training and Inference}
\label{sec:method:training}

We first train the shared dynamics \(q_\phi\) on observed
transitions, then freeze \(q_\phi\) and
vocabulary head \(b\) to optimize a zero-initialized
residual adapter.
Training combines positive-weighted multilabel BCE ($\mathcal L_{\mathrm{BCE}}$) on observed states with the imagined-state supplementation loss $\mathcal L_{\mathrm{pump}}$ defined in Eq.~\eqref{eq:pump-loss}.
A smooth-$L_1$ logit regularizer
($\mathcal L_{\mathrm{reg}}$) constrains
deviations from the frozen recognizer.
The overall objective is
\begin{equation}
\mathcal L
=
\lambda_{\mathrm{BCE}}\mathcal L_{\mathrm{BCE}}
+
\lambda_{\mathrm{pump}}\mathcal L_{\mathrm{pump}}
+
\lambda_{\mathrm{reg}}\mathcal L_{\mathrm{reg}}.
\label{eq:combined-objective}
\end{equation}
At inference, \Kin{} applies the bounded correction in Eq.~\eqref{eq:kin-activation} before pair-score fusion and ranking.

\section{Experiments}
\label{sec:experiment}

\subsection{Experimental Setup}
\paragraph{Datasets} We evaluate on PVSG~\cite{yang2023pvsg} and the academic VidOR portion of SVG2~\cite{gao2026svg2}, denoted SVG2-V. 
PVSG has 338 training and 62 validation videos with panoptic masks and temporally localized relations; SVG2-V has 7,000 training and 835 validation videos with mask-based object trajectories. Both benchmarks contain affirmative interaction predicates suited to studying relation dynamics.

\paragraph{Evaluation \& Metrics}
Our primary protocol adapts video-level top-$K$ relation-triplet evaluation~\cite{yang2023pvsg} to \emph{supplied-track temporal localization}. At 1\,Hz, ground-truth track IDs and masks are given. For each ordered pair and predicate, we join above-threshold frame scores over a maximum gap into a tube, score the tube using the maximum or mean active score, and rank all tubes once per video. A top-$K$ prediction recalls a ground-truth relation only when both track IDs and the predicate match and the temporal IoU of their sampled supports reaches 0.5 or 0.1. We report R/mR@20/50/100. 
Supplied tracks isolate temporal localization, while OpenPVSG also scores predicted masks and soft temporal overlap.
For secondary \emph{supplied-track frame-level prediction}, we rank pair--predicate predictions at each 1\, Hz frame and report box- and mask-based R/mR@20/50/100. 
Matches require exact track IDs and predicate, and all variants share experiment configurations.

\paragraph{Configurations} All variants share a frozen RelateAnything backbone~\cite{neau2026relateanything}, a trained-then-frozen latent dynamics model, and a residual adapter.
\Pump{} adds screened imagined states during training, while \Kin{} adjusts logits at inference.
Prior-method results follow released protocols and serve as context rather than direct comparisons.
Additional protocol details, baseline descriptions, and hyperparameters appear in the appendix.

\subsection{Main Results}

\paragraph{Performance on Supplied-Track VidSGG}
Tab.~\ref{tab:temporal-main} shows that \PumpKin{} improves relation-tube retrieval on both datasets. At the stricter vIoU=0.5, PVSG R/mR@100 increases from 32.52/20.27 to 35.00/22.87, while SVG2-V increases from 27.73/22.08 to 33.53/28.65. The gains persist at vIoU=0.1. Together, these results show stronger relation identification and temporal localization under the shared supplied-track protocol.

\begin{table}[t]
    \centering
    \caption{\textbf{\Pump{} and \Kin{} in supplied-track temporal localization.} Mask-based R/mR@K (\%) at vIoU 0.5 and 0.1.}
    \label{tab:abl}
    \resizebox{\linewidth}{!}{
    \begin{tabular}{llcccccc}
    \toprule[1pt]
    & \multirow{2}{*}{\textbf{Method}} & \multicolumn{3}{c}{\textbf{vIoU=0.5}} & \multicolumn{3}{c}{\textbf{vIoU=0.1}} \\
    \cmidrule{3-5} \cmidrule(l){6-8}
     & & R/mR@20 & R/mR@50 & R/mR@100 & R/mR@20 & R/mR@50 & R/mR@100 \\\midrule
    \multirow{4}{*}{\rotatebox[origin=c]{90}{\textit{PVSG}}} &
    RelateAnything & 17.54 / 11.88 & 26.53 / 16.98 & 32.52 / 20.27 & 26.19 / 20.57 & 39.51 / 32.83 & 49.94 / 41.28 \\
    & +\Kin{} & 17.66 / 12.14 & 26.73 / 16.84 & 32.59 / 20.10 & 26.86 / 21.58 & 38.33 / 32.89 & 49.96 / 41.37 \\
    &  +\Pump{} & \textbf{19.98} / 14.01 & 28.19 / 18.99 & \textbf{35.41} / 22.79 & 29.15 / 26.97 & 43.77 / 40.33 & 54.25 / 47.22 \\
    & \hlcell +\PumpKin{} & \hlcell 19.20 / \textbf{14.18} & \hlcell \textbf{28.56} / \textbf{19.55} & \hlcell 35.00 / \textbf{22.87} & \hlcell \textbf{29.30} / \textbf{27.27} & \hlcell \textbf{43.77} / \textbf{40.36} & \hlcell \textbf{54.27} / \textbf{47.41} \\\midrule
    \multirow{4}{*}{\rotatebox[origin=c]{90}{\textit{SVG2-V}}} &
    RelateAnything & 12.32 / 14.57 & 20.87 / 18.88 & 27.73 / 22.08 & 16.25 / 19.96 & 29.24 / 27.57 & 40.54 / 36.44 \\
    & +\Kin{} & 13.50 / 14.78 & 22.61 / 19.27 & 29.65 / 22.69 & 18.05 / 20.59 & 31.59 / 29.55 & 43.32 / 40.39 \\
    & +\Pump{} & 14.54 / 19.14 & 24.84 / 25.01 & 32.62 / 28.22 & 19.07 / 33.08 & 33.88 / 43.32 & 46.27 / 51.89 \\
    & \hlcell +\PumpKin{} & \hlcell\textbf{14.85} / \textbf{19.21} & \hlcell\textbf{25.48} / \textbf{25.07} & \hlcell\textbf{33.53} / \textbf{28.65} & \hlcell\textbf{19.62} / \textbf{34.53} & \hlcell\textbf{34.92} / \textbf{46.26} & \hlcell\textbf{47.94} / \textbf{54.14}\\\bottomrule[1pt]
    \end{tabular}
    }
    \end{table}

\begin{figure}[t]
\centering
\includegraphics[width=\linewidth]{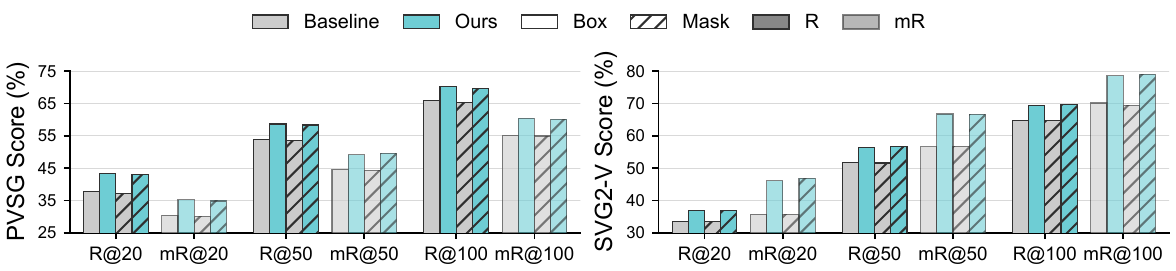}
\caption{\textbf{Supplied-track frame-level prediction on PVSG and SVG2-V.} Grouped bars show R/mR@20/50/100.}
\label{fig:frame-recognition}
\vspace{-5mm}
\end{figure}

\paragraph{Performance on Frame-level Prediction}
The secondary frame-level comparison (cf.~Fig.~\ref{fig:frame-recognition}) shows that the temporal gains are accompanied by stronger predicate ranking at individual sampled frames. With mask inputs @100, PVSG rises from 65.38/54.95 to 69.66/60.12 R/mR, and SVG2-V from 64.62/69.42 to 69.62/78.99. 
This consistent gain shows that the method strengthens relation prediction itself, alongside the temporal localization gains.

\subsection{Ablation Study}
\paragraph{Effectiveness of \Pump{} and \Kin{} on temporal localization}
\Pump{} delivers substantial temporal-localization gains on both datasets (cf.~Tab.~\ref{tab:abl}). 
At vIoU=0.5, it raises R/mR@100 from 32.52/20.27 to 35.41/22.79 on PVSG and from 27.73/22.08 to 32.62/28.22 on SVG2-V. 
Adding \Kin{} yields the strongest SVG2-V result, 33.53/28.65, and raises PVSG mR to 22.87. These results establish \Pump{} as the principal contributor to temporal retrieval, with \Kin{} providing further gains in mR on both datasets.

\paragraph{Effectiveness of \Pump{} and \Kin{} on frame-level prediction}
\Pump{} produces the largest frame-level prediction gains (cf.~Tab.~\ref{tab:abl-frame}). With mask inputs, it raises mR@100 from 54.95 to 59.31 on PVSG and from 69.42 to 78.23 on SVG2-V, while \Kin{} alone reaches 55.22 and 70.30. Their combination improves mR@100 further to 60.12 and 78.99. The gains at both the frame and tube levels show that stronger predicate ranking accompanies improved temporal retrieval.

\begin{table}[t]
    \centering
    \caption{\textbf{\Pump{} and \Kin{} in supplied-track frame-level recognition.} R/mR@K (\%) on PVSG and SVG2-V.}
    \label{tab:abl-frame}
    \resizebox{\linewidth}{!}{
    \begin{tabular}{llcccccc}
    \toprule[1pt]
     & \multirow{2}{*}{\textbf{Method}} & \multicolumn{3}{c}{\textbf{Box-based}} & \multicolumn{3}{c}{\textbf{Mask-based}} \\ \cmidrule(lr){3-5} \cmidrule(l){6-8}
     & & R/mR@20 & R/mR@50 & R/mR@100 & R/mR@20 & R/mR@50 & R/mR@100 \\
    \midrule
    \multirow{4}{*}{\rotatebox[origin=c]{90}{\textit{PVSG}}} & RelateAnything & 37.87 / 30.38 & 54.00 / 44.66 & 65.82 / 55.11 & 37.28 / 30.11 & 53.54 / 44.25 & 65.38 / 54.95  \\
    & +\Kin{}  & 37.79 / 30.32 & 54.08 / 44.59 & 66.15 / 55.26 & 37.23 / 30.38 & 53.61 / 44.53 & 65.69 / 55.22 \\
    & +\Pump{}  & 43.18 / 35.22 & 58.44 / 49.04 & 69.58 / 59.46 & 42.78 / 34.59 & 57.98 / 48.63 & 69.07 / 59.31 \\
     & \hlcell +\PumpKin{} & \hlcell \textbf{43.36} / \textbf{35.23} & \hlcell \textbf{58.65} / \textbf{49.19} & \hlcell \textbf{70.18} / \textbf{60.45} & \hlcell \textbf{42.93} / \textbf{34.86} & \hlcell \textbf{58.36} / \textbf{49.59} & \hlcell \textbf{69.66} / \textbf{60.12} \\
    \midrule
    \multirow{4}{*}{\rotatebox[origin=c]{90}{\textit{SVG2-V}}} &
    RelateAnything & 33.62 / 35.78 & 51.63 / 56.65 & 64.66 / 70.14 & 33.48 / 35.62 & 51.61 / 56.66 & 64.62 / 69.42 \\
    & +\Kin{} & 33.42 / 36.21 & 51.80 / 57.14 & 65.02 / 71.02 & 33.40 / 35.99 & 51.74 / 57.22 & 64.93 / 70.30 \\
    & +\Pump{} & \textbf{36.99} / 44.37 & 56.33 / 66.35 & 69.14 / 78.07 & 37.00 / 45.30 & 56.57 / 66.23 & 69.31 / 78.23 \\
    & \hlcell +\PumpKin{} & \hlcell 36.89 / \textbf{46.14} & \hlcell \textbf{56.41} / \textbf{66.75} & \hlcell \textbf{69.46} / \textbf{78.64} & \hlcell \textbf{37.02} / \textbf{46.81} & \hlcell \textbf{56.62} / \textbf{66.48} & \hlcell \textbf{69.62} / \textbf{78.99} \\
    \bottomrule[1pt]
    \end{tabular}
    }
    \end{table}

\begin{figure}[t]
\centering
\includegraphics[width=\linewidth]{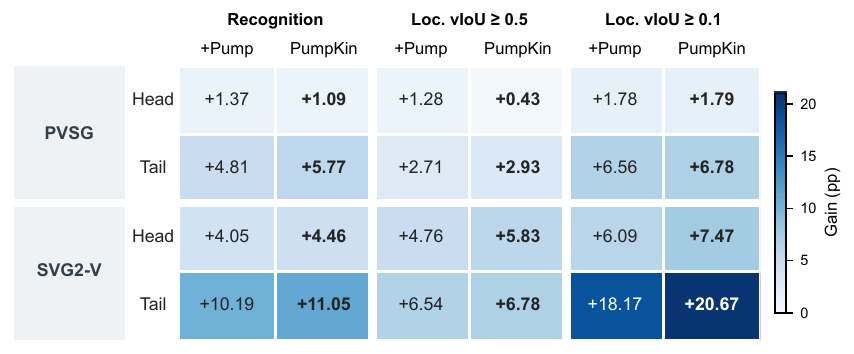}
\caption{\textbf{Supplied-track gains by relation-frequency group.} Each cell shows the mean gain (pp) compared to \cite{neau2026relateanything} for relation prediction or temporal localization at vIoU above 0.5 and 0.1.}
\label{fig:head-tail-gains}
\vspace{-2mm}
\end{figure}

\paragraph{Head-/tail-group gains}
Fig.~\ref{fig:head-tail-gains} compares  +\Pump{} with \PumpKin{} across relation-frequency groups. 
\Pump{} improves the reported score over \cite{neau2026relateanything} in every dataset, group, and task shown, with larger gains on tail than head relations. 
On SVG2-V tail, \PumpKin{} gains 11.05pp in prediction and 20.67 points in localization at vIoU=0.1, compared with 10.19 and 18.17 points for +\Pump{}. 
\Kin{} raises the tail prediction gain from 4.81 to 5.77 points on PVSG.
Thus, \Pump{} accounts for the main improvement, while \Kin{} provides a larger additional benefit in tail settings.

\begin{figure}[t]
\centering
\includegraphics[width=\linewidth]{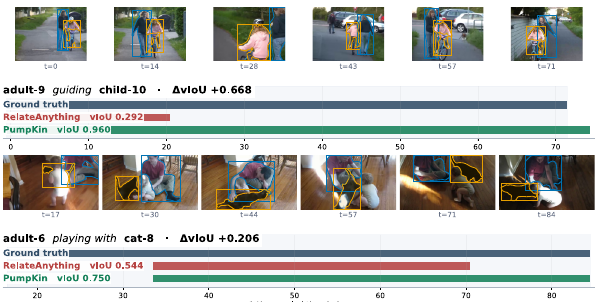}
\vspace{-4mm}
\caption{\textbf{Temporal relation localization with supplied tracks.} Sampled frames and object regions accompany the predicted intervals for adult--child \emph{guiding} (top) and adult--cat \emph{playing with} (bottom). Blue, red, and green bars denote ground truth, RelateAnything, and \PumpKin{}, respectively. 
}
\label{fig:qualitative-temporal}
\vspace{-4mm}
\end{figure}

\begin{figure}[t]
\centering
\includegraphics[width=\linewidth]{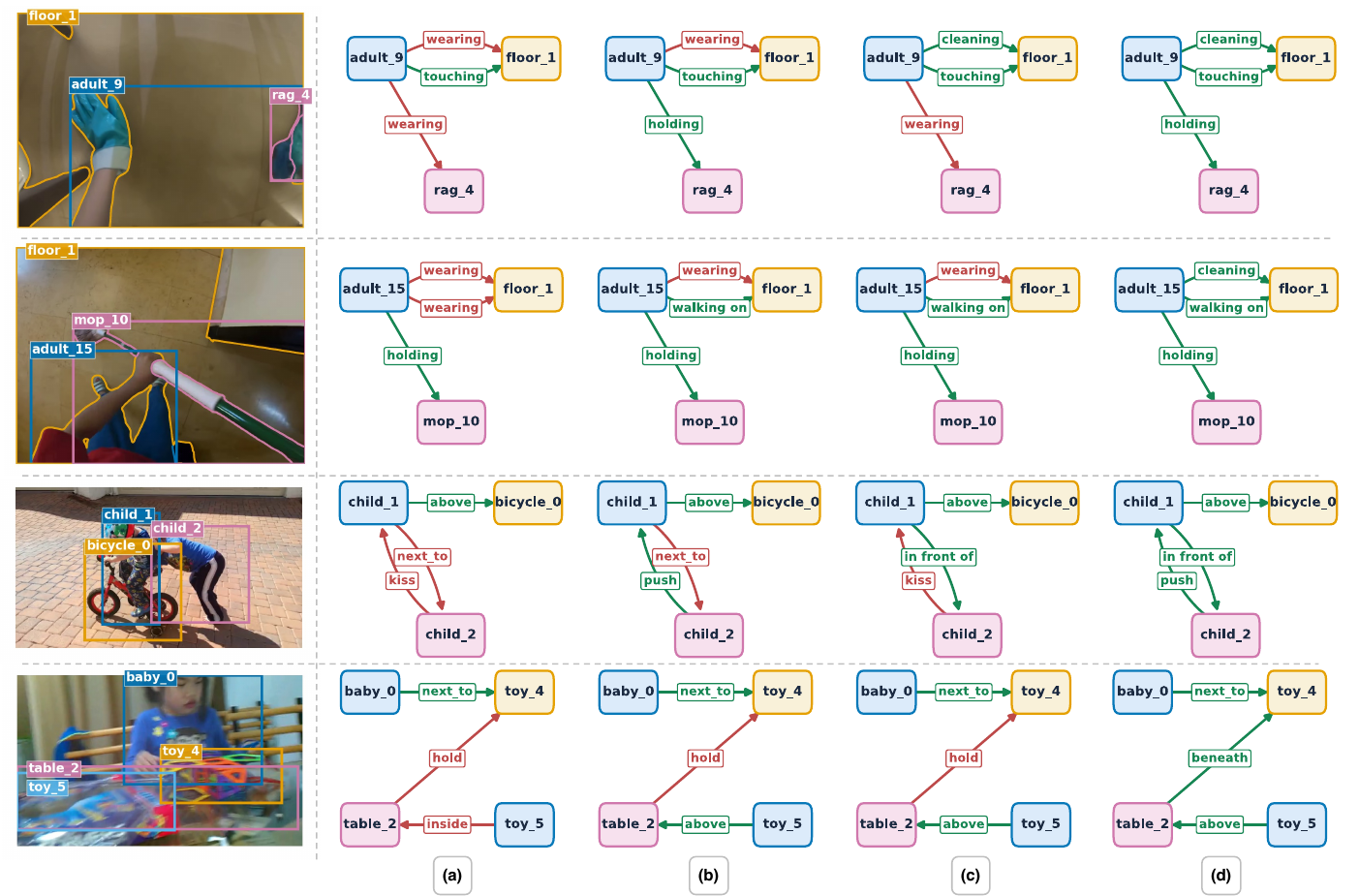}
\caption{\textbf{Frame-level relation predictions with supplied objects.} Each row shows a frame and scene graphs from (a) RelateAnything, (b) +\Kin{}, (c) +\Pump{}, and (d) +\PumpKin{}. Edges denote predicted predicates; green and red indicate visually consistent relations and mismatches, respectively.}
\label{fig:qualitative-scene-graphs}
\vspace{-4mm}
\end{figure}

\paragraph{Qualitative analysis}
Fig.~\ref{fig:qualitative-temporal} compares temporal localization using the same supplied object tracks. \PumpKin{} better aligns the \emph{guiding} and \emph{playing with} intervals with ground truth, improving vIoU from 0.292 to 0.960 and from 0.544 to 0.750, respectively.
\noindent
Fig.~\ref{fig:qualitative-scene-graphs} shows complementary corrections in frame-level relation prediction. In the cleaning examples, \Pump{} replaces the implausible \emph{wearing} relation with \emph{cleaning}, while \Kin{} recovers \emph{holding} between the person and the rag. \PumpKin{} captures both relations. The child--bicycle and baby--toy examples illustrate further refinements to interaction and spatial predicates.
\section{Conclusions and Limitations}
\label{sec:conclusion}

This work has presented \PumpKin{}, which leverages dynamical kinship across predicates to recognize rare relations in video scene graphs. Our balanced-risk analysis shows why uncertainty about a rare predicate’s conditional loss persists after class-prior correction and why screening imagined states must account for both incompatible proposals and valid variation. During training, \Pump{} draws on shared dynamics to propose variations of sparsely observed interactions and screens each proposal for compatibility with its intended predicate. At inference, \Kin{} uses forecast changes in predicate evidence to make bounded adjustments to current scores. On PVSG and SVG2-V with supplied tracks, \PumpKin{} improves temporal relation localization and frame-level recognition, with larger gains for tail predicates. These results suggest that learning how a rare interaction unfolds can draw on motion observed under other predicate labels.

\paragraph{Limitations}
Supplied-track evaluation leaves robustness to detection, segmentation, and tracking errors untested.
Screening may misjudge states, corrections may not consistently improve predictions, and supplementation requires positive examples.
Future work will assess coverage, strengthen validation, and evaluate predicted tracks.


{
    \small
    \bibliographystyle{ieeenat_fullname}
    \bibliography{main}
}

\clearpage
\setcounter{page}{1}
\maketitlesupplementary
\appendix


\section{Proof of the Risk-Discrepancy Bound}
\label{app:risk-discrepancy}

We first establish the mixture-risk bound under
integrability, then derive its bounded-loss
total-variation corollary.

\paragraph{Setup}
All distributions are defined on a common measurable
space $\mathcal Z$.
Fix a predictor $\theta$ whose loss
$\ell_\theta(\cdot,y)$ is measurable and integrable
under $P_y$, $\widehat P_y$, and $M_{\phi,y}$
for each class $y$.
Recall
\[
\begin{aligned}
r_y(\theta)
&=\mathbb E_{P_y}[\ell_\theta(Z,y)],\\
\widehat r_y(\theta)
&=\mathbb E_{\widehat P_y}[\ell_\theta(Z,y)],\\
\tilde P_y
&=(1-\alpha_y)\widehat P_y+\alpha_y M_{\phi,y},
\qquad \alpha_y\in[0,1].
\end{aligned}
\]
The discrepancies are
\[
\begin{aligned}
\epsilon_y(\theta)
&=\left|\widehat r_y(\theta)-r_y(\theta)\right|,\\
d_y(\theta)
&=\left|
\mathbb E_{M_{\phi,y}}[\ell_\theta(Z,y)]
-r_y(\theta)
\right|.
\end{aligned}
\]

\paragraph{Proof of Proposition~\ref{prop:risk-discrepancy}}
By linearity of expectation,
\[
\begin{aligned}
&\mathbb E_{\tilde P_y}[\ell_\theta(Z,y)]
-r_y(\theta)\\
&\quad=(1-\alpha_y)
\big[\widehat r_y(\theta)-r_y(\theta)\big]\\
&\qquad+\alpha_y
\big[\mathbb E_{M_{\phi,y}}[\ell_\theta(Z,y)]
-r_y(\theta)\big].
\end{aligned}
\]
The triangle inequality therefore gives
\begin{equation}
\begin{aligned}
&\left|
\mathbb E_{\tilde P_y}[\ell_\theta(Z,y)]
-r_y(\theta)
\right|\\
&\qquad\leq
(1-\alpha_y)\epsilon_y(\theta)
+\alpha_y d_y(\theta).
\end{aligned}
\label{eq:app-classwise-discrepancy}
\end{equation}
Since both $\tilde R$ and $R^\star$ average
conditional risks uniformly across classes,
\[
\begin{aligned}
&\left|\tilde R(\theta)-R^\star(\theta)\right|\\
&\quad\leq
\frac{1}{C}\sum_{y=1}^{C}
\left|
\mathbb E_{\tilde P_y}[\ell_\theta(Z,y)]
-r_y(\theta)
\right|\\
&\quad\leq
\frac{1}{C}\sum_{y=1}^{C}
\Big[
(1-\alpha_y)\epsilon_y(\theta)
+\alpha_y d_y(\theta)
\Big].
\end{aligned}
\]
This proves the proposition.

\paragraph{Total-variation corollary}
Suppose additionally that
$0\leq\ell_\theta(z,y)\leq L<\infty$.
We use the convention
\[
\operatorname{TV}(Q,P)
:=\sup_{A}|Q(A)-P(A)|.
\]
For any measurable $f:\mathcal Z\to[0,L]$,
the layer-cake identity expresses its expectation
through threshold probabilities:
\[
\mathbb E_Q[f]=\int_0^L Q(f>t)\,dt.
\]
Consequently,
\begin{equation}
\begin{aligned}
\left|\mathbb E_Q[f]-\mathbb E_P[f]\right|
&\leq
\int_0^L |Q(f>t)-P(f>t)|\,dt\\
&\leq L\,\operatorname{TV}(Q,P).
\end{aligned}
\label{eq:app-tv-expectation}
\end{equation}
Taking $f(z)=\ell_\theta(z,y)$ gives
\[
d_y(\theta)
\leq L\,\operatorname{TV}(M_{\phi,y},P_y).
\]
Substitution into the proposition yields
\[
\begin{aligned}
\left|\tilde R(\theta)-R^\star(\theta)\right|
\leq \frac{1}{C}\sum_{y=1}^{C}
\Big[
&(1-\alpha_y)\epsilon_y(\theta)\\
&+\alpha_y L\,
\operatorname{TV}(M_{\phi,y},P_y)
\Big].
\end{aligned}
\]

\paragraph{Interpretation and scope}
The result holds for any realized empirical distributions,
imagination model, and mixing coefficients, including
those constructed from the same observed data.
No independence between the data and the imagination
model is required.
The inequality also remains valid when evaluated at a
data-dependent predictor satisfying the integrability
assumptions. However, it supplies no statistical control
of the resulting discrepancy terms and therefore does
not establish a generalization or optimization guarantee.

For fixed $\theta$ and fixed component distributions,
the classwise upper bound can be written as
\[
\epsilon_y(\theta)
+\alpha_y\big[d_y(\theta)-\epsilon_y(\theta)\big].
\]
It decreases with $\alpha_y$ when
$d_y(\theta)<\epsilon_y(\theta)$.
This comparison concerns the upper bound: the actual
discrepancy also depends on cancellation between the
signed empirical and imagined errors.

The TV corollary requires bounded loss, whereas the
proposition requires only integrability.
Ordinary BCE and softplus are unbounded, so applying
the corollary requires an additional restriction,
such as clipping the loss or uniformly bounding logits.
Moreover, TV can be large even when the distributions
induce similar expected losses, making it a potentially
loose surrogate for $d_y(\theta)$.

Finally, $\tilde R$ uses the full expectation under
$M_{\phi,y}$. Replacing that expectation with a finite
imagined sample average introduces an additional
estimation discrepancy that is not included in the bound.

\section{Derivations for Selective Retention}
\label{app:plausibility-derivations}

We derive Observations~\ref{obs:1} and~\ref{obs:2} under the
contamination model in Eq.~\eqref{eq:imagination-contamination},
then examine the finite-sample effects of retention weighting.

\subsection{Derivation of Observation~\ref{obs:1}}
\label{app:contamination-retention}
Starting from the contamination model in
Eq.~\eqref{eq:imagination-contamination}, weighting each state
by $a_y(z)$ gives the unnormalized measure
\[
a_y(z)M_{\phi,y}(dz)
=
(1-\eta_y)a_y(z)P_y(dz)
+
\eta_y a_y(z)Q_y(dz).
\]
The total retained mass follows by linearity of expectation:
\begin{equation}
\begin{aligned}
\mathbb E_{M_{\phi,y}}[a_y(Z)]
&=
(1-\eta_y)\mathbb E_{P_y}[a_y(Z)]
+
\eta_y\mathbb E_{Q_y}[a_y(Z)]\\
&=
(1-\eta_y)\rho_{P,y}
+
\eta_y\rho_{Q,y}.
\end{aligned}
\end{equation}
Thus, $(1-\eta_y)\rho_{P,y}$ and $\eta_y\rho_{Q,y}$
are the retained masses of the target and mismatched
components, respectively.

Since $\rho_{P,y},\rho_{Q,y}>0$, define their normalized
weighted distributions as
\[
P_y^a(dz):=\frac{a_y(z)P_y(dz)}{\rho_{P,y}},
\qquad
Q_y^a(dz):=\frac{a_y(z)Q_y(dz)}{\rho_{Q,y}}.
\]
Substituting these expressions into
Eq.~\eqref{eq:weighted-imagination} yields
\begin{equation}
\begin{aligned}
M_{\phi,y}^a(dz)
&=
\frac{
(1-\eta_y)\rho_{P,y}P_y^a(dz)
+
\eta_y\rho_{Q,y}Q_y^a(dz)
}{
(1-\eta_y)\rho_{P,y}+\eta_y\rho_{Q,y}
}\\
&=
(1-\eta_y^a)P_y^a(dz)+\eta_y^a Q_y^a(dz),
\end{aligned}
\end{equation}
where the coefficient of $Q_y^a$ is
\[
\eta_y^a
=
\frac{\eta_y\rho_{Q,y}}
{(1-\eta_y)\rho_{P,y}+\eta_y\rho_{Q,y}},
\]
recovering Eq.~\eqref{eq:weighted-contamination}.
The post-weighting contamination proportion is therefore
the retained mismatched mass divided by the total retained
mass. This identity holds for soft weights in $[0,1]$
as well as binary acceptance rules, and does not require
the component distributions to have disjoint supports.

Finally, the denominator is positive, and $0<\eta_y<1$,
so
\[
\begin{aligned}
\eta_y^a<\eta_y
&\iff
\rho_{Q,y}<
(1-\eta_y)\rho_{P,y}+\eta_y\rho_{Q,y}\\
&\iff \rho_{Q,y}<\rho_{P,y}.
\end{aligned}
\]
\paragraph{Interpretation}
Weighting reduces the mismatched component's mixture
proportion precisely when its average retention is lower
than that of the target component. This statement concerns
the component proportions under the assumed decomposition;
weighting also changes $P_y$ to $P_y^a$, whose distortion
must be considered separately when bounding the discrepancy
from the target distribution.

\subsection{Derivation of Observation~\ref{obs:2}}
\label{app:retention-discrepancy}
For every measurable set $A$, the weighted-mixture identity gives
\[
\begin{aligned}
|M_{\phi,y}^a(A)-P_y(A)|
&\leq (1-\eta_y^a)|P_y^a(A)-P_y(A)|\\
&\quad+\eta_y^a|Q_y^a(A)-P_y(A)|.
\end{aligned}
\]
Taking suprema over $A$ and using $\operatorname{TV}(Q_y^a,P_y)\leq1$ proves
Eq.~\eqref{eq:weighted-imagination-discrepancy}.

\paragraph{Interpretation}
For the original mixture, subtraction gives the stronger identity
$\operatorname{TV}(M_{\phi,y},P_y)=\eta_y\operatorname{TV}(Q_y,P_y)$.
Consequently, comparison with $\eta_y$ compares conservative upper bounds,
not necessarily the actual discrepancies.

\paragraph{Quantifying discarded valid variation}
Since $dP_y^a/dP_y=a_y/\rho_{P,y}$,
\begin{equation}
\delta_y^a=\frac{\mathbb E_{P_y}|a_y(Z)-\rho_{P,y}|}{2\rho_{P,y}}.
\label{eq:retention-distortion-exact}
\end{equation}
For hard acceptance $a_y=\mathbb I_E$, this becomes
$\delta_y^a=1-P_y(E)=1-\rho_{P,y}$. Let
$r=(1-\eta_y)\rho_{P,y}+\eta_y\rho_{Q,y}\leq1$ be total retention.
Then the conservative bound after hard screening is
\[
\eta_y^a+(1-\eta_y^a)\delta_y^a
=1-\frac{(1-\eta_y)\rho_{P,y}^2}{r}.
\]
This quantity is at least $\eta_y$ when $r\geq\rho_{P,y}^2$.
Tightening instead requires $r<\rho_{P,y}^2$, equivalently
$\eta_y(\rho_{P,y}-\rho_{Q,y})>\rho_{P,y}(1-\rho_{P,y})$.
Thus hard screening can tighten the bound only when rejected contamination
outweighs the cost of discarded valid variation in this precise sense.

\paragraph{Preferential retention is insufficient: a counterexample}
Preferential retention in Observation~\ref{obs:1} alone does not guarantee closer agreement with the target distribution, motivating the valid-variation distortion term in Observation~\ref{obs:2}.
Let $P_y$ be uniform on $\{a,b\}$, let $Q_y$ be a point mass at $c$,
and let $\eta_y=1/5$. Set $a_y(a)=1$, $a_y(b)=0$, and $a_y(c)=1/10$.
Then $\rho_{P,y}=1/2>1/10=\rho_{Q,y}$ and $\eta_y^a=1/21<1/5$.
Nevertheless, $M_{\phi,y}^a=(20/21)\delta_a+(1/21)\delta_c$,
so $\operatorname{TV}(M_{\phi,y}^a,P_y)=1/2$, exceeding the original
TV of $1/5$. 
Thus, a lower contamination proportion can coexist with a larger discrepancy from the target distribution.

\subsection{Finite-Sample Effects of Retention Weighting}
\label{app:effective-sample-size}

Observations~\ref{obs:1} and~\ref{obs:2} characterize
retention weighting at the population level, but do
not account for finite-sample variability when only a
limited pool of imagined representations is available.

Consider $m_y$ imagined candidates
$\{\tilde Z_{y,j}\}_{j=1}^{m_y}$ with nonnegative
retention weights
$w_{y,j}=a_y(\tilde Z_{y,j})$.
When $\sum_j w_{y,j}>0$, the weighted empirical
expectation of a function $f$ is
\begin{equation}
\widehat{\mathbb E}_{M_{\phi,y}^a}[f]
=
\frac{
  \sum_{j=1}^{m_y}w_{y,j}f(\tilde Z_{y,j})
}{
  \sum_{j=1}^{m_y}w_{y,j}
}.
\end{equation}
A descriptive measure of weight concentration is the
effective sample size (ESS),
\begin{equation}
\operatorname{ESS}_y
=
\frac{
  \left(\sum_{j=1}^{m_y}w_{y,j}\right)^2
}{
  \sum_{j=1}^{m_y}w_{y,j}^2
}.
\label{eq:imagination-ess}
\end{equation}
For nonnegative weights with positive total weight,
$1\leq\operatorname{ESS}_y\leq m_y$.
Uniform positive weights yield the maximum ESS, whereas
concentration on a single candidate yields the minimum. These bounds
follow from
$\sum_jw_j^2\leq(\sum_jw_j)^2\leq m_y\sum_jw_j^2$.
For binary acceptance, ESS equals the number of accepted candidates.

Therefore, preferential retention of target-consistent
imagination does not necessarily improve finite-sample
estimation. Aggressive weighting can reduce the
effective contribution of the candidate pool, even when
it lowers the population-level contamination proportion.

ESS is used here as a descriptive diagnostic of weight
concentration, not as an exact estimator-variance formula
or a guarantee of improved generalization.

\subsection{Finite-Candidate Bound}
\label{app:finite-candidates}

We quantify how accurately a finite candidate pool estimates
the expected loss under the retained proposal distribution.
Fix the proposal model, retention function, and predictor,
then draw $m$ independent candidates $Z_j\sim M_{\phi,y}$.
Let $a_y(z)\in[0,1]$ be the retention weight and
$f(z)\in[0,L]$ the loss, with $L>0$.

Define the \emph{average retention} $r$ and the
\emph{retained expected loss} $\mu$ as
\[
r=\mathbb E[a_y(Z)]>0,
\qquad
\mu=\frac{\mathbb E[a_y(Z)f(Z)]}{r}.
\]
Their empirical counterparts use the
\emph{sample-average weight}
$\bar a=m^{-1}\sum_j a_y(Z_j)$ and the
\emph{sample-average weighted loss}
$\overline{af}=m^{-1}\sum_j a_y(Z_j)f(Z_j)$.
The resulting loss estimate is
$\widehat\mu=\overline{af}/\bar a$ whenever $\bar a>0$.

For a failure probability $\beta\in(0,1)$, define the
\emph{sampling tolerance}
$t=\sqrt{\log(4/\beta)/(2m)}$.
If $r>t$, then with probability at least $1-\beta$,
the denominator is positive and
\begin{equation}
|\widehat\mu-\mu|
\leq \frac{2Lt}{r-t}.
\label{eq:finite-retention-bound}
\end{equation}

\paragraph{Derivation}
Hoeffding's inequality and a union bound give
$|\bar a-r|\leq t$ and
$|\overline{af}-r\mu|\leq Lt$ simultaneously with
probability at least $1-\beta$.
Since $0\leq\mu\leq L$, the numerator of
$|\widehat\mu-\mu|$ is at most $2Lt$, while its
denominator is at least $r-t$.

\paragraph{Interpretation}
More candidates reduce the sampling tolerance $t$,
whereas lower average retention $r$ weakens this
conservative guarantee. The bound concerns estimation
of the retained expected loss $\mu$; it does not measure
its discrepancy from the target expected loss under $P_y$.
It requires independent candidates and functions fixed
before sampling, so it does not directly cover correlated
rollouts or a retention score or predictor fitted on the
same candidate pool.

For hard screening, $r$ is the acceptance probability,
and the probability that no candidate is accepted is
$(1-r)^m$. Assigning zero loss to an empty batch avoids
division by zero, but does not generally yield an
unbiased estimate of $\mu$.

\section{Connecting the Analysis to the Method}
\label{app:method-details}

Our theoretical target motivates a world-model-based approach to
class-balanced learning. The method uses shared dynamics to generate
relation-specific proposals, allocates proposals across predicates,
and screens them for compatibility with their assigned labels.
Together, these mechanisms are designed to approximate the target
distribution. The analysis makes this connection precise by
characterizing the distribution of accepted proposals and identifying
the factors that govern its discrepancy from the target.

\paragraph{From the theoretical target to multilabel training}
The categorical variable $Y$ in Sec.~\ref{sec:learning} indexes
\emph{positive predicate occurrences}, rather than mutually exclusive
labels. A state with several positive predicates contributes to the
conditional distribution of each corresponding predicate.
The theoretical risk therefore describes class-balanced learning
over positive relations.

This interpretation connects the analysis to the positive-relation
component of training. The implemented multilabel binary cross-entropy
(BCE) additionally supervises negative predicates.
Positive BCE weights and \Pump{}'s proposal allocation provide mechanisms
for adjusting the contribution of different predicates, but neither
alone ensures that the resulting objective equals the risk under
$P^\star$. The analysis below clarifies how generation and screening
jointly shape the positive samples used for learning.

\paragraph{From predictive kinship to relation-specific proposals}
The world model captures shared interaction dynamics through the
predictive kinship distribution $q_\phi(\cdot\mid h,c,\Delta)$.
Its conditioning information comprises the interaction history $h$,
pair context $c$, and prediction horizon $\Delta$; in the implementation,
the kinship context uses the seed state $z$, pair geometry, and horizon.

For an intended predicate $y$, \Pump{} selects an observed transition
whose future state is positive for $y$. Let $S_y$ denote the resulting
distribution of seed tuples $(z,h,c,\Delta)$.
Given this context, the world model samples a future state
$z'\sim q_\phi(\cdot\mid h,c,\Delta)$ and constructs
$\tilde z=z+\rho(z'-z)$, where $\rho$ controls the displacement
from the seed toward the sampled future.
For any measurable set $A$, these steps induce
\[
\begin{aligned}
M_{\phi,y}(A)
&= \int S_y(dz,dh,dc,d\Delta)\\
&\quad \times
\int \mathbb{I}_A\!\left(z+\rho(z'-z)\right)
q_\phi(dz'\mid h,c,\Delta).
\end{aligned}
\]
This expression connects shared predictive kinship to the
class-conditional distributions in the analysis:
$q_\phi$ supplies interaction variation learned across predicates,
while $S_y$ selects the contexts from which proposals for predicate
$y$ are generated. The predicate label determines transition
selection but is not an input to the world model.

These proposals provide candidate states for approximating the
target conditional for $y$. Transition fitting encourages consistency
with observed dynamics, while the subsequent screening step checks
compatibility with the intended predicate. Their combined effect
determines the accepted proposal distribution analyzed below.


\paragraph{Relative screening induces a marginal acceptance weight}
\label{app:relative-screening}
Screening may compare a proposal with a real future associated with
its seed. In this case, acceptance depends on both the proposal and
the seed context, rather than on a fixed threshold $\kappa_y$ applied
to the proposed state alone.

Let $U$ collect the seed information used by screening, let $Z$
denote the proposed state, and let $A_y(U,Z)\in\{0,1\}$ indicate
acceptance. Define
\begin{gather*}
a_y(z)
=
\mathbb{E}\!\left[A_y(U,Z)\mid Z=z,Y=y\right],
\\
r_y
=
\mathbb{E}_{M_{\phi,y}}[a_y(Z)].
\end{gather*}
Here, $a_y(z)$ is the acceptance probability after averaging over
seed contexts, and $r_y$ is the acceptance rate for predicate $y$.
For $r_y>0$, the accepted class-conditional distribution is
\[
M_{\phi,y}^{a}(dz)
=
\frac{a_y(z)M_{\phi,y}(dz)}{r_y}.
\]
This is the same reweighting form used in the analysis.
Relative screening therefore fits the theoretical framework through
its marginal acceptance function. Although each screening decision
is binary, $a_y(z)$ can take any value in $[0,1]$ because acceptance
may vary across seed contexts.

\paragraph{Proposal allocation and screening jointly determine class balance}
\label{app:accepted-class-weights}
Let $\nu_y$ be the probability of proposing predicate $y$, including
the interval-uniform exploration branch. A proposal has label $y$
and is accepted with probability
\[
P(Y=y,A=1)=\nu_y r_y.
\]
Provided that the overall acceptance probability is positive, the
class distribution among accepted proposals is therefore
\begin{equation}
\omega_y
=
P(Y=y\mid A=1)
=
\frac{\nu_y r_y}{\sum_c \nu_c r_c}.
\label{eq:accepted-class-weights}
\end{equation}
This expression connects \Pump{}'s allocation to the effective training
distribution: a predicate's contribution depends on both how often
it is proposed and how often its proposals pass screening.
Consequently, uniform proposal allocation yields uniform accepted
class weights only when acceptance rates are also equal.

In the large-pool limit, the positive-only objective over accepted
proposals is
\[
R_{\mathrm{acc}}^{+}(\theta)
=
\sum_{y:\,\nu_y r_y>0}
\omega_y
\mathbb{E}_{Z\sim M_{\phi,y}^{a}}
\left[\zeta(-l_{\theta,y}(Z))\right],
\]
where $\zeta(\cdot)$ is softplus function.
This objective makes the connection to the theoretical target
explicit. It equals the uniform-class positive-relation target risk
when the accepted class weights are uniform over the target predicates
and each accepted conditional $M_{\phi,y}^{a}$ matches its corresponding
target conditional. More generally, discrepancies in these class
weights and conditionals determine the gap between the accepted
proposal distribution and the target.

The world model, screening, and proposal allocation thus provide
complementary mechanisms for approximating the target:
generation constructs candidate conditionals, screening reweights
them, and allocation controls their relative frequency before
acceptance. The analysis characterizes this construction rather
than assuming exact matching.
Finite-batch normalization by the number of accepted proposals,
including the convention for empty accepted batches, introduces
additional sampling effects. The analytical coefficient $\alpha_y$
describes the theoretical mixture and is not a training hyperparameter.

\paragraph{When distributional approximation yields an optimization guarantee}
The preceding connection explains how the method constructs a
distribution intended to approximate the target. To translate a
risk discrepancy bound into an optimization guarantee, a sufficient
stronger condition is that the discrepancy be bounded uniformly
over a common predictor class $\Theta$:
\[
\sup_{\theta\in\Theta}
\left|\tilde R(\theta)-R^\star(\theta)\right|
\leq D.
\]
If $\hat\theta$ minimizes $\tilde R$ to accuracy $\xi$, so that
\[
\tilde R(\hat\theta)
\leq
\inf_{\theta\in\Theta}\tilde R(\theta)+\xi,
\]
then
\[
R^\star(\hat\theta)
\leq
\inf_{\theta\in\Theta}R^\star(\theta)+2D+\xi.
\]
Indeed, for any $\theta\in\Theta$,
\[
R^\star(\hat\theta)
\leq \tilde R(\hat\theta)+D
\leq \tilde R(\theta)+\xi+D
\leq R^\star(\theta)+\xi+2D,
\]
and taking the infimum gives the result.

This implication explains why approximating the target risk is useful
for learning. Our pointwise proposition characterizes risk discrepancy
for a fixed predictor; it does not establish the uniform condition
above. Moreover, the implemented multilabel objective includes terms
beyond the analyzed positive-relation risk. The theory therefore
motivates the method's construction and identifies the sources of
approximation error, without claiming an optimization guarantee
for the full training procedure.

\subsection{Stability of \Kin{}}
\label{app:kin-stability}

The distributional analysis above concerns the samples used for
learning. \Kin{} provides a complementary mechanism for incorporating
context into predictions through bounded logit corrections.
We next show how its correction bound controls changes in
probabilities, odds, BCE loss, and logit ordering.

\paragraph{Bounded logit corrections.}
Write $l_{t,y}=l_{\theta,y}(z_t)$ and
$d_{t,y}=l'_{t,y}-l_{t,y}$.
For finite logits, $\beta>0$, $\tau,c,\gamma\geq0$,
$m_y\in\{0,1\}$, and $0<\hat\pi_y\leq1$, the confidence
factor lies in $[0,1]$ and $|s_{t,y}|\leq1$.
Eq.~\eqref{eq:kin-activation} therefore gives
\[
|d_{t,y}|
\leq m_y\min\{c,\tau R_y\}
=:c_y.
\]
Thus, the mask, correction scale, and clipping threshold explicitly
control the maximum influence of \Kin{} on each predicate.

\paragraph{Changes in probabilities and odds}
Since $\sigma'(l)=\sigma(l)(1-\sigma(l))\leq1/4$,
\[
\left|\sigma(l'_{t,y})-\sigma(l_{t,y})\right|
\leq \frac{c_y}{4}.
\]
The odds associated with logit $l$ equal $e^l$.
\Kin{} therefore multiplies the odds by $e^{d_{t,y}}$, giving
\[
e^{-c_y}
\leq
\frac{
\sigma(l'_{t,y})/[1-\sigma(l'_{t,y})]
}{
\sigma(l_{t,y})/[1-\sigma(l_{t,y})]
}
\leq e^{c_y}.
\]

\paragraph{Changes in BCE loss}
For unweighted binary cross-entropy,
\[
g(l,x)=\zeta(l)-xl,
\qquad x\in\{0,1\},
\]
we have
$|\partial g/\partial l|=|\sigma(l)-x|\leq1$.
Consequently,
\[
|g(l'_{t,y},x)-g(l_{t,y},x)|\leq c_y.
\]
This bound holds without assuming that the loss itself is bounded.
For BCE with a nonnegative positive-class weight $w_y$, the bound
becomes $\max\{1,w_y\}c_y$.

\paragraph{Preservation of sufficiently large logit margins}
Two logits cannot reverse order when their original margin exceeds
the sum of their correction bounds. In particular,
\[
l_{t,i}-l_{t,j}>c_i+c_j
\quad\Longrightarrow\quad
l'_{t,i}>l'_{t,j}.
\]
This property concerns logits before pair-dependent score fusion;
it does not imply a recall guarantee.

Together, these properties show that \Kin{} incorporates contextual
information with explicitly limited influence.
They bound the magnitude of a correction, not its correctness:
an incorrectly signed correction can still worsen prediction,
and clipping alone does not establish calibration.
For numerical evaluation, probabilities must be clipped away
from $0$ and $1$ before logit conversion, and missing predecessor
contexts require an explicit fallback.

\section{Implementation Details}
\label{sec:implementation}
\label{app:experimental-details}

\subsection{Observed States and Shared Dynamics}
For the supplied-track task in Sec.~\ref{sec:experiment}, we evaluate each ordered pair of distinct tracks $(i,j)$ at each sampled time $t$. The frozen RelateAnything encoder concatenates semantic and spatial pair features to form the observed state $z_t^{ij}$ used in Sec.~\ref{sec:method:dynamics}. The frozen vocabulary head $b$ and residual adapter produce the predicate logits $l_\theta(z_t^{ij})$.

The world model $q_\phi$ in Eq.~\eqref{eq:dynamics-objective} has a single hidden layer of width 512 in its trunk, a learned 32-dimensional horizon embedding, four forecast horizons, and four Gaussian components. After fitting, the same frozen model supplies the sampled futures for \Pump{} and the forecast evidence for \Kin{}.

\subsection{Allocation Statistics and Sampling}
We compute the allocation statistics once before adapter fitting. The class counts $n_y$ use all valid fitting futures. To estimate difficulty and support sparsity in Eqs.~\eqref{eq:pump-scores} and~\eqref{eq:pump-coverage}, we take up to 8,192 valid futures at evenly spaced indices. The subset positive for $y$ forms $\mathcal Q_y$. If this subset is empty, we set $s_y^{\mathrm{diff}}=0$ before clipping. For $s_y^{\mathrm{supp}}$, we clip each nearest-positive-reference distance to $[0.05,5]$ before averaging. If no positive query--reference comparison is available, we set $s_y^{\mathrm{supp}}=1$.

The sampler uses the three-factor allocation in Eq.~\eqref{eq:pump-allocation} with clipped difficulty and support sparsity
\[
\begin{aligned}
\bar s_y^{\mathrm{diff}} &= \operatorname{clip}_{[0.05,1]}(s_y^{\mathrm{diff}}),\\
\bar s_y^{\mathrm{supp}} &= \operatorname{clip}_{[0.05,5]}(s_y^{\mathrm{supp}}).
\end{aligned}
\]

For a budget $B$, $\lfloor(1-u)B\rfloor$ draws first select a predicate from Eq.~\eqref{eq:pump-allocation}, then uniformly select an interval having that predicate at a valid future horizon. The remaining draws select an eligible positive interval uniformly and then one of its future-positive predicates uniformly. The default is $u=0.25$. Within each selected interval, the horizon is chosen uniformly among futures positive for the intended predicate $y$. This mixture of focal and interval-uniform draws generally assigns unequal probability to predicates, whereas classes receive equal weight in Eq.~\eqref{eq:balanced-risk}.

The selected interval and horizon specify the observed transition used in Eq.~\eqref{eq:pump-generation}. We draw a future from $q_\phi$ and move the seed toward that draw by a fraction $\rho$ ($0.4$ on PVSG and $0.3$ on SVG2-V). We screen the resulting proposal $\widetilde z_i$ for its intended predicate $y_i$.

\subsection{Reference Support and Acceptance}
For each proposal $\tilde z_i$ generated by Eq.~\eqref{eq:pump-generation}, \Pump{} tests whether the observed reference states support its intended predicate $y_i$. This test supplies the acceptance indicator $A_i$ in Sec.~\ref{sec:method:pump}.

We build the reference bank from observed states and their predicate labels. We reserve examples for each predicate represented in the reference split and fill the remaining slots by sampling uniformly from that split. On PVSG, we add up to eight adapter-fitting examples for each predicate still absent from the bank.

For a state $z$ and a reference $r$, let $\bar z$ and $\bar r$ denote their coordinates standardized using the bank mean and standard deviation in each dimension, with a standard-deviation floor of $0.1$. For latent dimension $d$ and bandwidth $h=0.5$, the kernel similarity is
\[
D(z,r)=\frac{\|\bar z-\bar r\|_2^2}{d},\qquad
K(z,r)=\exp\!\left(-\frac{D(z,r)}{2h^2}\right).
\]
For predicate $y$, let $k_y^+(z)$ and $k_y^-(z)$ be the mean values of $K(z,r)$ over bank entries whose labels include or exclude $y$, respectively. If either group is empty or $k_y^+(z)<10^{-4}$, we set $r_y^{\mathrm{sup}}(z)=0$. Otherwise, the support score is
\begin{equation}
r_y^{\mathrm{sup}}(z)
=\frac{k_y^+(z)}{\max\!\left\{k_y^+(z)+k_y^-(z),\,10^{-12}\right\}}.
\label{eq:reference-support}
\end{equation}
The ratio measures how strongly the state resembles positive references relative to negative ones. The floor on $k_y^+(z)$ prevents a state far from both groups from receiving a high score on relative similarity alone.

Let $z_i^{\mathrm{real}}$ be the observed future at the same interval and horizon used to generate $\tilde z_i$. We write $\kappa_i$ for the threshold $\kappa_{y_i}$ of Sec.~\ref{sec:method:pump} evaluated for proposal $i$. On PVSG the threshold is fixed. On SVG2-V it depends on the support of the aligned observed future:
\begin{equation}
\begin{aligned}
\kappa_i &=
\begin{cases}
0.7, & \text{PVSG},\\
\max\!\left\{0.05,\,0.9\,r_{y_i}^{\mathrm{sup}}(z_i^{\mathrm{real}})\right\},
 & \text{SVG2-V},
\end{cases}\\
A_i &= \mathbb I\!\left[r_{y_i}^{\mathrm{sup}}(\tilde z_i)\geq\kappa_i\right].
\end{aligned}
\label{eq:pump-acceptance-details}
\end{equation}
When $A_i=1$, proposal $i$ contributes a positive training term for $y_i$ in Eq.~\eqref{eq:pump-loss}. For the relative rule, averaging this binary decision over seed contexts conditional on the proposal and intended predicate gives the retention weight $a_y(z)$ in Eq.~\eqref{eq:pump-retained-distribution}, as derived in Appendix~\ref{app:relative-screening}.

\subsection{Real Supervision and Anchoring}
The adapter objective in Eq.~\eqref{eq:combined-objective} combines the accepted-proposal loss with two terms evaluated on observed states.
To construct a real minibatch, we sample fitting intervals uniformly, then sample one valid future horizon uniformly within each interval. Let $N$ count valid fitting futures, $n_y$ count those positive for predicate $y$, and $x^{\mathrm{real}}\in\{0,1\}^C$ be the observed multilabel target. We train on the observed labels with weighted binary cross-entropy
\begin{align}
 \mathcal L_{\mathrm{BCE}} &=\operatorname{BCE}_{w^{\mathrm{real}}}
      (l_\theta(z^{\mathrm{real}}),x^{\mathrm{real}}), \\
 w_y^{\mathrm{real}} &=\operatorname{clip}_{[1,20]}
 \!\left[\left(\frac{\max(N-n_y,1)}{\max(n_y,1)}\right)^\nu\right].
\end{align}

The anchor is the mean smooth-$L_1$ loss
$\mathcal L_{\mathrm{reg}}=
\operatorname{SmoothL1}(l_\theta(z^{\mathrm{real}}),b(z^{\mathrm{real}}))$.
We average each real loss over minibatch examples and predicates. For \Pump{}, we take a single average over all accepted intended positives in the batch, pooling across classes.

We use AdamW for both stages. For the adapter, we use 1,000 updates, a real minibatch size of 1,024, a constant learning rate of 3e-5, and weight decay $0.01$. In the order of Eq.~\eqref{eq:combined-objective}, the loss weights are $(\lambda_{\mathrm{BCE}},\lambda_{\mathrm{pump}},\lambda_{\mathrm{reg}})=(0.1,0.5,2)$. The positive-weight exponent is $\nu=0.5$, and the smooth-$L_1$ transition is $1$.
All experiments are conducted using 4 NVIDIA RTX A6000 48GB GPUs.

\subsection{\Kin{} Inference and Scoring}
\paragraph{Forecast evidence}
For an ordered track pair observed at time $t$, \Kin{} uses the same pair at the immediately preceding sampled time $t-1$. If that observation is missing, the predicate logit passes directly to pair-score fusion with $l'_{t,y}=l_{\theta,y}(z_t)$. Otherwise, the frozen dynamics model draws $M=4$ first-horizon forecasts from the preceding context. As in Sec.~\ref{sec:method:kin}, we apply the frozen vocabulary head to each forecast and average its predicate probabilities to obtain $\tilde u_{t,y}$. We compare this average with the same head's probability $u_{t-1,y}$ on the observed predecessor. In Eq.~\eqref{eq:temporal-contrast}, we clip both probabilities to $[10^{-4},1-10^{-4}]$ before taking their logits. The sensitivity multiplying the logit difference is the inverse temperature, \ie \(\beta=2\).
The resulting $s_{t,y}$ is positive when forecast evidence for $y$ exceeds predecessor evidence and negative when it falls below it. All inputs are available by time $t$.

\paragraph{Predicate eligibility and correction}
On PVSG, $m_y=1$ if the reference bank contains a positive example for $y$, and $m_y=0$ otherwise. Eligible predicates use the signed signal $s_{t,y}$. On SVG2-V, $m_y=1$ for every predicate. For tail predicates, we substitute $\max(s_{t,y},0)$ for $s_{t,y}$ in both the confidence factor $f_{t,y}$ and the correction in Eq.~\eqref{eq:kin-activation}. A negative forecast signal therefore leaves a tail predicate's logit unchanged.

For the rarity factor $R_y$, let $n_y$ count valid fitting futures positive for $y$ and let $C$ be the vocabulary size. We use
\[
\widehat\pi_y=\frac{n_y+1}{\sum_{c=1}^{C}n_c+C},
R_y=-\log\!\left(\operatorname{clip}_{[10^{-6},1-10^{-6}]}(\widehat\pi_y)\right).
\]
Both datasets use focusing exponent $\gamma=2$, correction scale $\tau=0.8$, and clipping magnitude $\xi=0.5$. Thus Eq.~\eqref{eq:kin-activation} can shift the current adapter logit by at most $0.5$ in either direction before fusion.

\paragraph{Pair-score fusion and ranking}
Let $l_t^{\mathrm{pair}}$ denote the pair logit for the ordered subject and object at time $t$. We combine it with the corrected predicate logit $l'_{t,y}$ (Eq.~\eqref{eq:kin-activation}) and calibrate the sum to obtain the score used in Sec.~\ref{sec:experiment}:
\begin{equation}
 \operatorname{score}_{t,y}=
 \sigma\!\left(a_{\mathrm{cal}}
 [l'_{t,y}+w_{\mathrm{pair}}l_t^{\mathrm{pair}}]+b_{\mathrm{cal}}\right).
\end{equation}
Both datasets use the same Platt-style sigmoid mapping with $w_{\mathrm{pair}}=1$, slope $a_{\mathrm{cal}}=0.5651$, and intercept $b_{\mathrm{cal}}=-1.9623$. The positive slope preserves the ordering of fused logits within each frame. The mapping determines which fused logits exceed the score threshold used for temporal localization.
For frame-level relation prediction (Fig.~\ref{fig:frame-recognition}), we rank pair--predicate predictions by this score within each sampled frame at 1\,Hz. For temporal localization (Tab.~\ref{tab:temporal-main}), we link above-threshold scores for the same ordered pair and predicate across the allowed gap, then rank the resulting tubes within each video. A match requires the correct track IDs and predicate and sufficient temporal IoU.

\end{document}